\documentclass{article} 
\usepackage{iclr2027_conference,times}

\usepackage{amsmath,amsfonts,bm}

\def\eqref#1{equation~\ref{#1}}

\def\1{\bm{1}}

\DeclareMathAlphabet{\mathsfit}{\encodingdefault}{\sfdefault}{m}{sl}
\SetMathAlphabet{\mathsfit}{bold}{\encodingdefault}{\sfdefault}{bx}{n}

\usepackage{hyperref}
\usepackage{url}
\usepackage{booktabs}
\usepackage{multirow} 
\usepackage{graphicx}
\usepackage{wrapfig}
\usepackage{caption}
\usepackage{xcolor}

\title{Training Recipes Leak Through Behavioral Fingerprints in Text-to-Image Diffusion Models}

\author{
Shovon Paul \quad Xiali Hei \\
University of Louisiana at Lafayette \\
Lafayette, Louisiana, USA \\
\texttt{\{shovon.paul1, xiali.hei\}@louisiana.edu}
}

\iclrfinalcopy 
\begin{document}

\maketitle
\begin{abstract}
A deployed text-to-image diffusion model exposes generated images while keeping
its fine-tuning procedure hidden. Training choices such as LoRA rank and
scaling, learning rate, batch size, and training steps therefore appear
inaccessible to a black-box user. We show that generated images can nevertheless
reveal these choices. We present the first systematic study of whether
fine-tuning hyperparameters of text-to-image diffusion models can be inferred
from generated images alone. Given only black-box query access, we probe a
target model with a fixed set of prompts and summarize its generations into a
behavioral fingerprint using semantic, perceptual, and low-level image
statistics. We then train predictors on fingerprints from shadow models with
known recipes to infer the target model's hidden hyperparameters. Across 297
LoRA models, we recover five of six varied hyperparameters at rates
significantly above chance. LoRA rank leaves the strongest fingerprint: we
recover it with 85.4\% exact accuracy and 100\% accuracy within one grid step.
When we consider all six predictions jointly, we recover the complete recipe
exactly in 9.8\% of cases, compared with a 0.21\% uniform-chance baseline, a
48$\times$ increase over chance. We continue to recover rank significantly
above chance across changes in model architecture, base-model weights, and
fine-tuning data, and we find that controlling for adapter drift does not
remove the signal. We also recover rank using only 96 generated images and
continue to detect its fingerprint under substantial output perturbations. In contrast, LoRA dropout exhibits weak and classifier-dependent evidence of recovery. These results
show that fine-tuning leaves persistent but uneven behavioral fingerprints in
generated images, allowing black-box outputs to reveal parts of an otherwise
hidden training recipe.
\end{abstract}

\vspace{-4mm}
\section{Introduction}
\label{sec:introduction}
\vspace{-4mm}
Text-to-image diffusion models provide a powerful foundation for image
generation~\citep{ho2020denoising,rombach2022highresolution,
saharia2022photorealistic}, and practitioners commonly adapt pretrained models
to new subjects, styles, and domains. Parameter-efficient methods such as
Low-Rank Adaptation (LoRA) make this process practical by updating a small
number of additional parameters while keeping the base model
fixed~\citep{hu2022lora}. The resulting model, however, depends not only on
its training data and base checkpoint but also on choices such as LoRA rank
and scaling, learning rate, batch size, and fine-tuning steps
~\citep{hu2022lora,wang2025lorapro,yen2025lorarite}. These choices can encode
valuable training know-how~\citep{wang2018stealing}, yet a generation API does
not explicitly reveal them.

This paper asks whether generated images reveal these choices anyway:
\emph{does a fine-tuning recipe leave enough information in a model's
black-box behavior to be recovered?} Prior work shows that deployed models can
leak information beyond what their interfaces explicitly expose. Model
extraction can recover aspects of a model through prediction
interfaces~\citep{tramer2016stealing}, and hyperparameter-stealing attacks can
recover training choices under stronger access assumptions
~\citep{wang2018stealing}. For diffusion models, privacy attacks have instead
shown that model behavior can reveal information about the training data, such
as whether a particular example was used for training
~\citep{duan2023diffusion,tang2024membership,li2025blackboxmia,pang2025blackbox}. Whether
generated images also reveal the \emph{fine-tuning procedure itself} remains
largely unexplored.

We show that they do. Our key observation is that different fine-tuning
recipes leave subtle but measurable differences in generated behavior. We
capture these differences with a \emph{behavioral fingerprint}: a compact
representation that aggregates semantic, perceptual, and low-level statistics
over generations from a controlled set of prompts. We construct shadow
diffusion models with known recipes, extract their fingerprints, and learn to
map these fingerprints to individual training choices. We then apply the
learned mapping to unseen models using only their generated images.

Across 297 LoRA models, we find evidence of
above-chance recovery for five of six varied
hyperparameters, although statistical significance
depends on the predictor. LoRA rank leaves the
strongest fingerprint, reaching 85.4\%
classification accuracy. For all 48 models with
unseen rank values, the two highest-probability
classes bracket the true rank, while continuous
predictions preserve rank ordering with Spearman
$\rho=0.813$. The leakage persists under changes in model
architecture, base-model weights, and fine-tuning data, while LoRA dropout exhibits
only weak and classifier-dependent evidence of recovery. When we consider all six
hyperparameters jointly, we recover the complete recipe exactly in 9.8\% of
cases, compared with a 0.21\% uniform-chance baseline---a 48$\times$ increase
over chance. These results show that fine-tuning leaves persistent but uneven
behavioral fingerprints in generated images.

Our contributions are:
\begin{itemize}
    \item To the best of our knowledge, we present
    the first systematic study of
    \emph{training-recipe inference} for
    text-to-image diffusion models, investigating
    whether black-box generations reveal the
    fine-tuning choices that produced a model.

    \item We introduce a behavioral-fingerprinting
    approach that uses shadow models with known
    recipes to infer hidden training choices from
    semantic, perceptual, and low-level statistics
    of generated images. Across 297 LoRA models,
    we find evidence of statistically significant
    recovery for five of six varied hyperparameters
    across the evaluated predictors.

    \item We show that recipe leakage is structured
    but heterogeneous. LoRA rank reaches 85.4\%
    classification accuracy, exhibits systematic
    behavior on unseen rank values, and remains
    detectable across model and data shifts.
    In contrast, evidence of LoRA dropout recovery
    is weak and classifier-dependent.
\end{itemize}

\vspace{-4mm}
\section{Related Work}
\label{sec:related_work}
\vspace{-3mm}
\paragraph{Model Extraction and Hyperparameter Stealing.}
Black-box prediction interfaces can reveal information beyond their intended
outputs. Model extraction attacks recover model functionality or parameters
through query access~\citep{tramer2016stealing}. More closely related, Wang
and Gong~\citep{wang2018stealing} showed that training hyperparameters can
themselves be inferred from trained models, developing attacks for classical
machine-learning models and neural networks. Our setting differs in both
interface and target: we infer multiple fine-tuning choices of text-to-image
diffusion models from generated images alone, without access to model
parameters, gradients, adapters, or prediction logits.

\vspace{-3mm}
\paragraph{Confidentiality and Privacy in Generative Models.}
Generative models can expose information about their training data. Diffusion
models can memorize and reproduce training examples
~\citep{carlini2023extracting}, while membership-inference attacks determine
whether individual samples contributed to training
~\citep{duan2023diffusion,tang2024membership,li2025blackboxmia,
pang2025blackbox}. Pang and Wang~\citep{pang2025blackbox}, in particular,
study black-box membership inference against fine-tuned diffusion models using
similarities between generated outputs and candidate training samples.
Beyond individual records, property-inference attacks recover aggregate
properties of training data~\citep{ganju2018property,zhang2021leakage,
wang2024property}. These works ask \emph{what data} contributed to training.
We instead ask \emph{how the model was fine-tuned}: our target is the training
recipe itself. The unit of inference therefore shifts from individual records
or dataset properties to the fine-tuned model and its training run.

\vspace{-3mm}
\paragraph{Model Fingerprinting and Watermarking.}
Model fingerprinting and watermarking use characteristic or deliberately
embedded signals to identify models, verify ownership, or trace generated
content. Tree-Ring Watermarks embed signals into the diffusion sampling
process~\citep{wen2023treerings}, while adversarial fingerprinting methods
identify neural networks from distinctive responses to crafted queries
~\citep{xu2024adversarialfingerprinting}. We use \emph{behavioral fingerprints} for a
different purpose. Our method introduces no
watermark or trigger and does not attempt to
identify individual models. Instead, it
aggregates naturally occurring differences
in generated images to infer the fine-tuning
choices that produced a model.

\vspace{-3mm}
\paragraph{Model Parsing.}
Asnani et al.~\citep{asnani2023reverse}
introduced image-based model parsing to infer
generator architecture and loss-function choices
using learned fingerprints and prediction networks.
Guo et al.~\citep{guo2024tracing}
extended this paradigm by explicitly modeling
dependencies among generator hyperparameters
through a learnable graph pooling network.
Our work builds on this general paradigm but
investigates a distinct inference target:
the fine-tuning recipe of a pretrained
text-to-image diffusion model.
In our primary setting, the base checkpoint,
architecture, and training corpus are fixed,
while six LoRA hyperparameters vary.
We construct model-level behavioral fingerprints
from controlled black-box queries and evaluate
recipe recovery under unseen configurations,
architecture and data shifts, and changes
in inference conditions.

\vspace{-4mm}
\section{Problem Formulation and Threat Model}
\label{sec:threat_model}
\vspace{-3mm}
\subsection{Problem Formulation}
\vspace{-2mm}
Let $M_{\theta_0}$ denote a pretrained
text-to-image diffusion model, $\mathcal{D}$
a fine-tuning dataset, and $\mathcal{A}$
a fine-tuning procedure. A training recipe
$\lambda=(\lambda_1,\ldots,\lambda_K)$
specifies $K$ fine-tuning hyperparameters.
The resulting model is
\begin{equation}
    M_{\lambda}
    =
    \mathcal{A}
    (M_{\theta_0},\mathcal{D};\lambda).
    \label{eq:finetuning}
\end{equation}
In our primary setting, $K=6$, comprising
LoRA rank, LoRA scaling, learning rate,
batch size, fine-tuning steps, and dropout.
Our primary evaluation fixes the base model
and fine-tuning dataset to isolate 
recipe-dependent differences.

The deployed model provides black-box
generation access. Let $\mathcal{P}$ be
a set of text prompts and $\mathcal{S}$
a set of inference seeds. For a prompt
$p\in\mathcal{P}$ and seed
$s\in\mathcal{S}$, the attacker observes
the generated image $M_{\lambda}(p,s)$.
We represent the collected observations as
\begin{equation}
    \mathcal{O}(M_{\lambda})
    =
    \bigl(
    M_{\lambda}(p,s)
    \bigr)_{(p,s)\in
    \mathcal{P}\times\mathcal{S}}.
    \label{eq:observations}
\end{equation}
All other inference settings are fixed
unless explicitly varied in a robustness
experiment.

\vspace{-3mm}
\subsection{Threat Model}
\vspace{-2mm}
\paragraph{Adversary Goal.}
The adversary aims to recover the victim's hidden
fine-tuning recipe from its generated images.
For each recipe component $\lambda_k$, where
$k\in\{1,\ldots,K\}$, the attacker seeks to
estimate its value using behavioral information
extracted from black-box observations.
The attacker targets properties of the
fine-tuning procedure rather than model
parameters or individual training records.
We consider both component-wise recovery and
joint recovery of the complete recipe.

\vspace{-2mm}
\paragraph{Adversary Capabilities and Knowledge.}
Following prior work on black-box inference against
generative and diffusion models
~\citep{duan2023diffusion,li2025blackboxmia,
pang2025blackbox}, we consider a black-box
interface that accepts attacker-selected text
prompts and inference seeds and returns the
resulting images. The attacker cannot inspect
the victim's internal state or access its
fine-tuning weights, LoRA adapters, gradients,
optimizer state, training trajectory,
configuration files, or training logs.
The attacker also receives no labels
revealing the victim's recipe.

We assume that the attacker knows and can
execute the public base-model checkpoint
used to fine-tune the victim. The attacker
also has access to auxiliary images from
the same data domain as the victim's
training corpus and can independently
fine-tune shadow models under known
recipes without requiring the victim's
exact training examples.

Our primary evaluation uses the same fine-tuning
corpus for shadow and victim models to isolate
recipe-dependent behavioral differences.
We then relax this assumption by evaluating
victims trained on disjoint images from the
same domain. This evaluation uses matched
training recipes to isolate the effect of
training-data overlap. We further investigate
transferability across different base-model
weights, model architectures, and fine-tuning
domains.
The primary evaluation aligns inference seeds
across shadow and victim models.
We also evaluate a seed-independent setting
in which the attacker cannot select or align
the victim's inference seeds.

\vspace{-4mm}
\section{Behavioral Fingerprinting Attack}
\label{sec:method}
\vspace{-2mm}

\begin{figure*}[t]
    \centering
    \includegraphics[
        width=0.99\textwidth
    ]{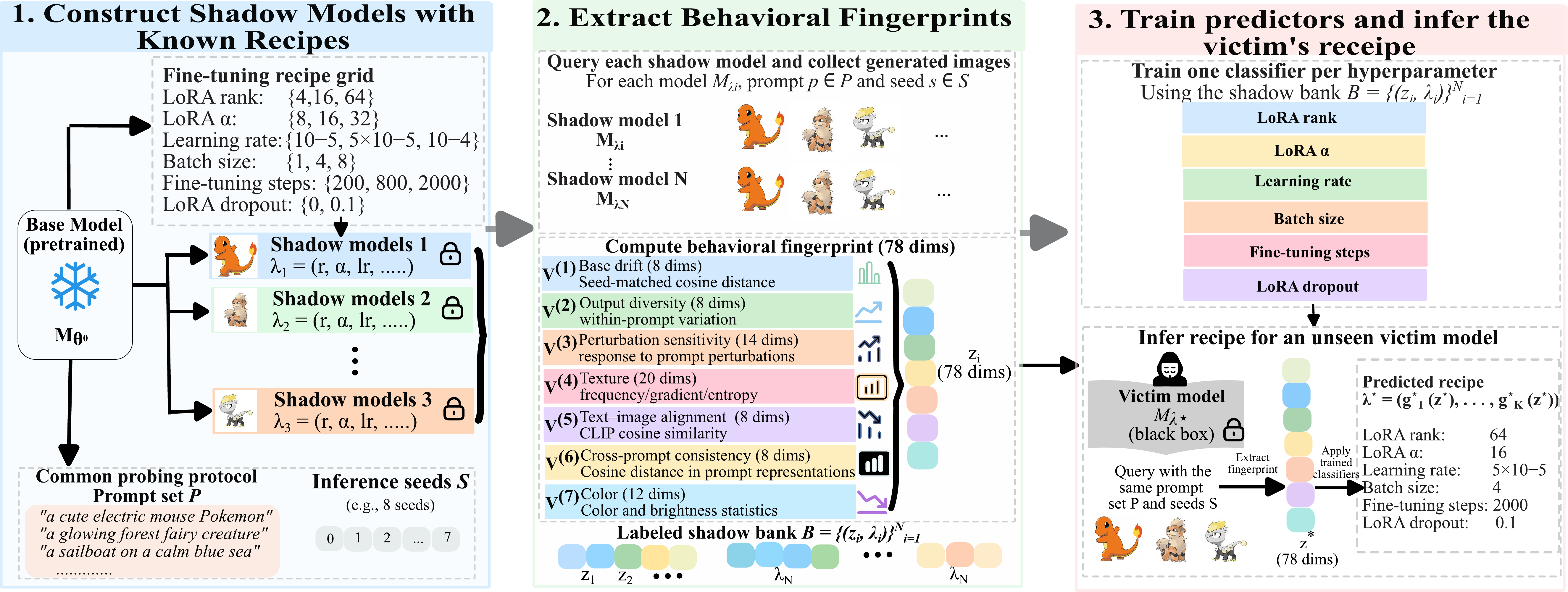}\vspace{-2mm}
    \caption{
    Overview of the proposed black-box
    training-recipe inference framework.
    The attacker fine-tunes shadow diffusion
    models under known recipes and queries
    them using a common probing protocol.
    Behavioral fingerprints extracted from
    the generated images are used to train
    hyperparameter predictors, which are
    subsequently applied to an unseen victim
    using only its generated images.
}\vspace{-5mm}
    \label{fig:workflow}
\end{figure*}

\vspace{-1mm}
\subsection{Attack Overview}
\label{sec:attack_overview}
\vspace{-2mm}
Our attack exploits differences in generation
behavior induced by fine-tuning choices.
Rather than inferring a recipe from individual
images, we aggregate observations across
controlled prompts and inference seeds into
a model-level behavioral fingerprint.

As illustrated in Figure~\ref{fig:workflow},
the attack proceeds in three stages.
First, the attacker constructs $N$ shadow
diffusion models with known training recipes
$\{\lambda_i\}_{i=1}^{N}$, where $N$
denotes the number of shadow models and
$\lambda_i$ is the recipe used to train
shadow model $i$.

Second, the attacker queries each shadow
model $M_{\lambda_i}$ using the same
probing protocol and extracts a fingerprint
\begin{equation}
    \mathbf{z}_i
    =
    F_{\theta_0}
    \left(
        \mathcal{O}(M_{\lambda_i})
    \right)
    \in\mathbb{R}^{d},
    \label{eq:shadow_fingerprint}
\end{equation}
where $F_{\theta_0}$ denotes the
fingerprint extractor conditioned on
the known base checkpoint
$M_{\theta_0}$, and $d$ is the
fingerprint dimension. The extractor
uses paired base-model generations
when computing base drift.
Our implementation uses $d=78$.
The resulting labeled shadow bank is
\begin{equation}
    \mathcal{B}
    =
    \left\{
        (\mathbf{z}_i,\lambda_i)
    \right\}_{i=1}^{N}.
    \label{eq:shadow_fingerprints}
\end{equation}
Third, the attacker trains predictors
that associate behavioral fingerprints
with individual recipe components and
applies them to an unseen victim using
only its generated images. The victim
does not contribute to predictor training.

\vspace{-3mm}
\subsection{Shadow-Model Construction}
\label{sec:shadow_bank}
\vspace{-2mm}
The attacker independently fine-tunes
shadow diffusion models from a known
base checkpoint under different recipes,
while controlling other training conditions.

Our primary evaluation uses 297 LoRA
models partitioned at the model level
into training shadows and held-out
evaluation models. Thus, $N$ denotes
the number of training shadows in a
given split, rather than the entire
model collection. The recipes vary
the targeted hyperparameters while
approximately balancing their marginal
distributions.

Each shadow model is queried using
the common prompt and seed sets
$\mathcal{P}$ and $\mathcal{S}$.
Its fingerprint and known recipe
form one labeled observation in
$\mathcal{B}$. Appendix~\ref{app:shadow_bank}
details the recipe grid, bank
composition, and training configuration.

\vspace{-2mm}
\subsection{Behavioral Fingerprint}
\label{sec:fingerprint}
\vspace{-2mm}
We construct a behavioral fingerprint
that captures recipe-dependent differences
in generation behavior. It combines
semantic, perceptual, and low-level
image statistics measured across
controlled prompts and inference seeds.

The fingerprint comprises seven feature blocks,
denoted by $\mathbf{v}^{(1)},\ldots,\mathbf{v}^{(7)}$.
$\mathbf{v}^{(1)}$ measures drift from the base model by comparing
generations produced under matching prompts and seeds.
$\mathbf{v}^{(2)}$ captures output diversity through differences
among generations of the same prompt.
$\mathbf{v}^{(3)}$ measures sensitivity to controlled prompt
perturbations.
$\mathbf{v}^{(4)}$ summarizes texture through frequency,
gradient, and entropy statistics.
$\mathbf{v}^{(5)}$ measures text--image alignment, while
$\mathbf{v}^{(6)}$ captures consistency across different prompts.
Finally, $\mathbf{v}^{(7)}$ summarizes color and luminance.
Together, these blocks characterize how a model responds to
controlled changes in its inputs and sampling conditions.
Appendix~\ref{app:fingerprint_details} provides their exact
definitions, aggregation rules, and dimensionalities.

For shadow model $i$, these blocks
are concatenated into
\begin{equation}
    \mathbf{z}_i
    =
    \left[
        \mathbf{v}_i^{(1)}
        \Vert \cdots \Vert
        \mathbf{v}_i^{(7)}
    \right]
    \in\mathbb{R}^{78},
    \label{eq:fingerprint}
\end{equation}
where $\Vert$ denotes vector
concatenation and
$\mathbf{v}_i^{(j)}$ denotes the
$j$th feature block. Their respective
dimensions are
$(8,8,14,20,8,8,12)$.
Of the 78 dimensions, 40 are shared
across encoder configurations:
20 texture and 12 color statistics
computed from raw pixels, and eight
text--image alignment features computed
using a fixed CLIP ViT-B/32 model.
The remaining 38 dimensions are computed
in the selected visual encoder's
embedding space.

For embedding-based measurements, let $E(x)$ denote the
$\ell_2$-normalized representation of image $x$ produced by a
frozen visual encoder. As an example, we measure base-model
drift using the cosine distance between generations from the
fine-tuned model and its base checkpoint:
\begin{equation}
    d_{\mathrm{base}}(p,s)
    =
    1-
    \left\langle
        E\!\left(M_{\lambda_i}(p,s)\right),
        E\!\left(M_{\theta_0}(p,s)\right)
    \right\rangle,
    \label{eq:base_drift}
\end{equation}
We aggregate these distances across
matched prompts and seeds to obtain
$\mathbf{v}_i^{(1)}$.

We instantiate the embedding-based feature
blocks separately using frozen DINOv2,
CLIP, and DeiT encoders, producing a
78-dimensional fingerprint for each encoder.
The pixel-level blocks remain unchanged
across encoder choices. 
For simplicity, we omit the visual encoder
index from the fingerprint extractor
$F_{\theta_0}$.

\vspace{-3mm}
\subsection{Recipe Inference}
\label{sec:recipe_inference}
\vspace{-2mm}
We formulate recipe inference as
supervised learning over model-level
behavioral fingerprints.
For each recipe component
$k\in\{1,\ldots,K\}$, let
$\mathcal{Y}_k$ denote its set of
candidate values. Using the labeled
shadow bank $\mathcal{B}$, the attacker
learns a predictor $g_k^\star$
for component $k$:
\begin{equation}
    g_k^\star
    =
    \arg\min_{g\in\mathcal{G}_k}
    \frac{1}{N}
    \sum_{i=1}^{N}
    \ell_k
    \left(
        g(\mathbf{z}_i),
        \lambda_{i,k}
    \right),
    \label{eq:attack_objective}
\end{equation}
where $\mathcal{G}_k$ denotes the
candidate predictor class,
$\ell_k$ is its training loss,
and $\lambda_{i,k}\in\mathcal{Y}_k$
is the value of component $k$
in shadow model $i$.

Let $M_{\lambda^\star}$ denote an
unseen victim model with hidden
recipe $\lambda^\star$. The attacker
collects its black-box observations
and extracts the fingerprint
\begin{equation}
    \mathbf{z}^\star
    =
    F_{\theta_0}
    \left(
        \mathcal{O}(M_{\lambda^\star})
    \right).
    \label{eq:victim_fingerprint}
\end{equation}
The estimated recipe is
\begin{equation}
    \hat{\lambda}^\star
    =
    \left(
        g_1^\star(\mathbf{z}^\star),
        \ldots,
        g_K^\star(\mathbf{z}^\star)
    \right).
    \label{eq:attack_prediction}
\end{equation}
We evaluate component-wise accuracy and
joint recovery, which requires all recipe
components to be predicted correctly.
Training and evaluation use disjoint
model-level splits.  In the primary setting, predictors classify
each hyperparameter among candidate values
represented in the shadow bank. We separately
evaluate whether rank fingerprints generalize
to values outside the training grid.

\vspace{-4mm}
\section{Experimental Evaluation}
\label{sec:experiments}
\vspace{-3mm}
\subsection{Experimental Setup}
\label{sec:experimental_setup}
\vspace{-2mm}
\paragraph{Models and Probing.}
We evaluate 297 Stable Diffusion v1.5 models
fine-tuned with LoRA across six recipe
dimensions: rank, scaling, learning rate,
batch size, training steps, and dropout.
The collection comprises one 27-model
factorial bank and two 135-model banks.
All models are trained on the same
833-image Pok\'emon dataset and queried
using 96 prompts and eight inference
seeds, yielding 768 images per model.
We extract 78-dimensional behavioral
fingerprints using DINOv2, CLIP, and DeiT.
Appendices~\ref{app:shadow_bank} and
\ref{app:fingerprint_details} provide
the training and fingerprint details.

\vspace{-2mm}
\paragraph{Predictors and Evaluation.}
We evaluate RF, XGBoost, logistic
regression, and two multi-head neural
networks (MLP-Shared and MLP-Split).
We use three-fold, ten-repeat
model-level cross-validation stratified
by LoRA rank, fitting preprocessing
exclusively on training folds.
We report mean accuracy and standard
deviation across repeats and compare
against uniform, majority-class, and
stratified-random baselines.
A fixed 300-tree RF provides a
selection-independent reference
for component-wise and joint recovery.

\vspace{-2mm}
\paragraph{Statistical Testing.}
We assess recovery using 1,000 label
permutations per predictor and
hyperparameter, with each permutation
evaluated using a single three-fold pass.
We apply Benjamini--Hochberg correction
across the six hyperparameters separately
for each predictor and visual encoder.
Since this procedure does not account
for selection among the five predictors,
we treat best-of-five results as exploratory.
Further details appear in
Appendix~\ref{app:permutation_details}.

\vspace{-3mm}
\subsection{Training-Recipe Recovery}
\label{sec:recipe_recovery}
\vspace{-2mm}
Table~\ref{tab:recipe_recovery} reports
individual hyperparameter recovery using
DINOv2 fingerprints from 297 LoRA models.
All five predictors are evaluated on
held-out models using repeated model-level
cross-validation.

\begin{table*}[t]
\centering
\caption{
Individual hyperparameter recovery using
DINOv2 fingerprints from 297 LoRA models.
Accuracy (\%) is reported as mean $\pm$
standard deviation over ten repetitions
of three-fold model-level cross-validation.
Bold indicates the highest accuracy per row.
$\dagger$ denotes results that are not
significant after multiple-testing correction
($q\geq0.05$). Significance tests are
predictor-specific and do not correct
for best-of-five selection.
}
\label{tab:recipe_recovery}
\resizebox{\textwidth}{!}{%
\begin{tabular}{lcccccccc}
\toprule
\textbf{Hyperparameter}
& \textbf{Chance}
& \textbf{Majority}
& \textbf{Stratified}
& \textbf{RF}
& \textbf{XGB}
& \textbf{LogReg}
& \textbf{MLP-Shared}
& \textbf{MLP-Split} \\
\midrule

LoRA rank
& 33.3
& $34.0 \pm 0.0$
& $34.4 \pm 1.6$
& $\mathbf{85.4 \pm 1.5}$
& $84.6 \pm 1.6$
& $81.3 \pm 1.7$
& $77.3 \pm 0.9$
& $84.5 \pm 1.2$ \\

LoRA scaling
& 33.3
& $38.4 \pm 0.0$
& $35.5 \pm 1.6$
& $\mathbf{72.8 \pm 2.1}$
& $71.4 \pm 1.2$
& $62.7 \pm 2.0$
& $57.1 \pm 1.6$
& $71.3 \pm 2.4$ \\

Learning rate
& 33.3
& $29.8 \pm 2.0$
& $33.1 \pm 2.7$
& $54.4 \pm 3.7$
& $\mathbf{55.7 \pm 2.9}$
& $49.4 \pm 3.2$
& $48.4 \pm 2.4$
& $53.1 \pm 2.6$ \\

Batch size
& 33.3
& $36.1 \pm 3.3$
& $33.6 \pm 2.6$
& $\mathbf{49.4 \pm 2.0}$
& $49.0 \pm 1.4$
& $44.4 \pm 2.5$
& $39.4 \pm 2.5$
& $47.4 \pm 2.8$ \\

Training steps
& 33.3
& $31.6 \pm 1.8$
& $33.8 \pm 2.2$
& $\mathbf{55.9 \pm 2.1}$
& $55.6 \pm 2.1$
& $53.6 \pm 2.9$
& $48.5 \pm 1.8$
& $55.0 \pm 1.8$ \\

LoRA dropout
& 50.0
& $53.8 \pm 3.1$
& $50.1 \pm 2.7$
& $55.0 \pm 2.1^{\dagger}$
& $\mathbf{56.4 \pm 2.0}$
& $55.2 \pm 2.1$
& $52.8 \pm 2.0^{\dagger}$
& $56.1 \pm 2.6^{\dagger}$ \\

\bottomrule
\end{tabular}%
}\vspace{-3mm}
\end{table*}

\vspace{-2mm}
\paragraph{Individual Hyperparameter Recovery.}
LoRA rank exhibits the strongest signal,
reaching 85.4\% accuracy against a 34.4\%
stratified baseline (Table~\ref{tab:recipe_recovery}).
LoRA scaling reaches 72.8\%, compared
with a 38.4\% majority-class baseline.
Learning rate, training steps, and batch
size also show statistically significant
recovery, with the fixed RF achieving
54.4\%, 55.9\%, and 49.4\% accuracy,
respectively. Tree-based predictors
achieve the highest accuracy across
all six hyperparameters. The fixed RF
remains within 1.5 percentage points
of the best predictor for every component.

\vspace{-2mm}
\paragraph{LoRA Dropout.}
Dropout exhibits weaker and less consistent
recovery. Although XGBoost reaches 56.4\%,
it exceeds the majority-class baseline
by only 2.6 percentage points.
XGBoost and logistic regression yield
significant permutation-test results,
whereas the fixed RF (55.0\%,
$q=0.101$) and both neural predictors
do not. These tests assess dependence
between fingerprints and recipe labels,
rather than improvement over the
majority-class baseline, and do not
correct for best-of-five selection.
We therefore interpret dropout recovery
as limited and predictor-dependent.

\vspace{-2mm}
\paragraph{Comparison with Model Parsing.}

Under identical model-level cross-validation
splits and query budgets, our DINOv2-based
pipeline outperforms the adapted FEN+PN
method of Asnani et al.~\citep{asnani2023reverse}
on LoRA rank (85.4\% vs.\ 79.2\%),
scaling (72.8\% vs.\ 64.2\%),
batch size (49.4\% vs.\ 40.0\%),
and training steps (55.9\% vs.\ 51.8\%),
with all four differences significant
after Benjamini--Hochberg correction.
Learning rate and dropout show no
significant differences.
This comparison concerns complete
inference pipelines rather than
fingerprint representations alone
(Appendix~\ref{app:model_parsing}).

\vspace{-2mm}
\paragraph{Fine-Tuning Method Identification.}

Beyond LoRA recipe recovery, our fingerprints
distinguish full-UNet fine-tuning from LoRA
with 86.1--86.5\% accuracy across encoders.
Accuracy remains 86.8--87.8\% after
matching learning rates, training steps,
and batch sizes, indicating that the
signal is not solely explained by these
recipe differences
(Appendix~\ref{app:finetuning_method}).

\vspace{-3mm}
\subsection{Joint Training-Recipe Recovery}
\label{sec:joint_recovery}
\vspace{-2mm}
Recovering individual hyperparameters does
not necessarily imply recovery of the
complete training recipe. We therefore
evaluate exact joint recovery, requiring
all six hyperparameters to be correctly
predicted for the same held-out model.
We use a fixed 300-tree RF for each
component and align predictions across
identical model-level cross-validation
splits.


\vspace{-2mm}
\paragraph{Exact Recipe Recovery.}
Table~\ref{tab:joint_recovery} reports
exact recovery rates of 9.80\%,
10.24\%, and 9.60\% using DINOv2,
CLIP, and DeiT fingerprints,
respectively. These correspond to
approximately 47--50 times the
theoretical uniform-guessing
probability of 0.21\% across
the complete recipe grid.

\vspace{-2mm}
\paragraph{Interpretation.}
Joint recovery is substantially more
restrictive than component-wise
prediction, requiring six
simultaneously correct predictions.
The comparable results across encoders
suggest that joint recipe information
is not confined to one visual
representation. Nevertheless,
complete recovery remains unsuccessful
for most held-out models.
Additional evaluation details appear
in Appendix~\ref{app:joint_details}.

\vspace{-3mm}
\subsection{Off-Grid Rank Generalization}
\label{sec:offgrid_rank}
\vspace{-2mm}
We examine whether rank fingerprints
generalize beyond the training grid
$\{4,16,64\}$. Using the 297-model
shadow bank, we evaluate 48 independently
fine-tuned models with six unseen ranks:
$\{6,8,12,24,32,48\}$, with eight
models per rank.

\vspace{-2mm}
\paragraph{Experimental Design.}
We evaluate two complementary tasks.
First, we test whether the two
highest-probability RF classes bracket
the true rank, against a 66.7\%
uniform-chance reference.
Second, we train a regressor on
$\log_2$ rank and measure Spearman
correlation and mean absolute error
(MAE) on unseen ranks.



\begin{figure}[t]
\centering
\includegraphics[
    width=\columnwidth,
    height=5cm,
    keepaspectratio
]{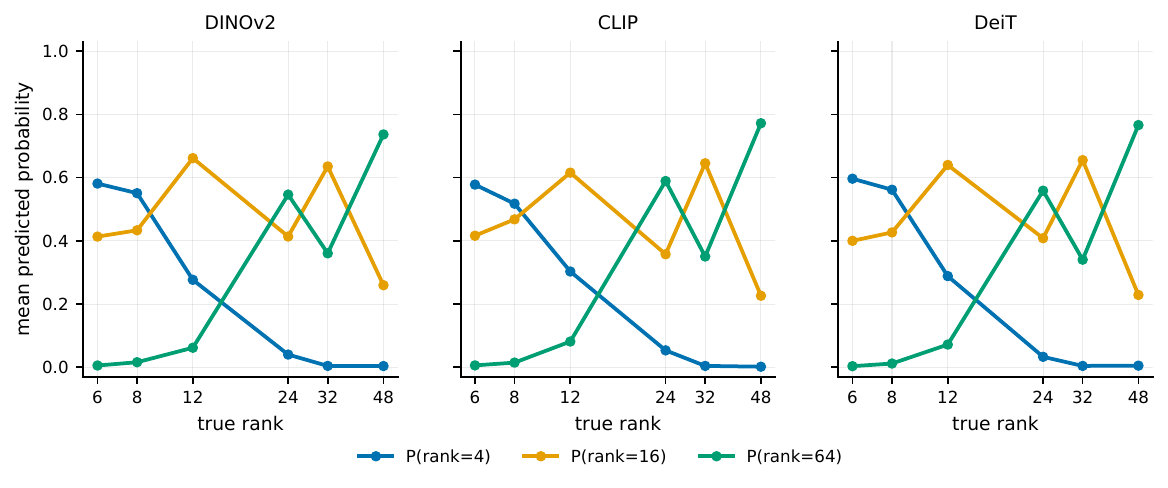}
\vspace{-2mm}
\caption{
Rank-class probabilities for 48 models
with six unseen LoRA ranks, using
DINOv2, CLIP, and DeiT.
Predictions are over training ranks
$\{4,16,64\}$, not continuous ranks.
}
\label{fig:offgrid_interpolation}
\vspace{-3mm}
\end{figure}

\vspace{-2mm}
\paragraph{Recovery of Unseen Ranks.}
Figure~\ref{fig:offgrid_interpolation}
shows how predicted class probabilities
vary across unseen ranks. All three
encoders achieve 100\% bracketing
accuracy, compared with a 66.7\%
uniform-chance reference.
The corresponding Spearman correlations
are 0.813, 0.782, and 0.807 for
DINOv2, CLIP, and DeiT, with
$\log_2$-rank MAEs of 0.682, 0.691,
and 0.708, respectively.
The probability transitions are not
strictly monotonic, including an
inversion between ranks 24 and 32.
These results support rank ordering
and bracketing, rather than exact
recovery of continuous rank.

The rank-24/32 inversion is associated
with LoRA scaling: stratifying by
$\alpha$ removes the inversion across
all three encoders.
For DINOv2, the median absolute
prediction error is 0.60 in
$\log_2$-rank units (approximately
a factor of 1.5), with 77\% of
unseen-rank models predicted within
a factor of two.
Detailed error distributions and
scaling analysis appear in
Appendix~\ref{app:offgrid_rank}.

\vspace{-3mm}
\subsection{Generalization Across Model and Data Shifts}
\label{sec:cross_domain}
\vspace{-2mm}
We examine whether fingerprints transfer
across model architectures, base-model
weights, and fine-tuning datasets without
retraining the attacker's predictors.

\vspace{-3mm}
\paragraph{Experimental Design.}
We evaluate three distribution shifts:
138 Stable Diffusion v2.1 victims,
72 victims using Realistic Vision v5.1,
and 72 victims trained on Naruto images
instead of Pok\'emon. For SD v2.1,
we consider architecture-aware and
architecture-blind settings, which use
the victim's actual base checkpoint
and the original shadow checkpoint,
respectively, to compute base drift.
All predictors are trained exclusively
on the original 297-model shadow bank.

\begin{wraptable}{r}{0.48\textwidth}
    \centering
    \vspace{-10pt}

    \caption{
    Exact six-component recipe recovery using
    fixed random forests. Results are mean
    accuracy (\%) $\pm$ standard deviation
    over ten repetitions of three-fold
    model-level cross-validation. Chance
    lift is relative to independent,
    uniform guessing.
    }\vspace{-2mm}
    \label{tab:joint_recovery}

    \small
    \setlength{\tabcolsep}{3pt}
    \begin{tabular}{@{}lcc@{}}
        \toprule
        \textbf{Encoder}
        & \textbf{Exact Recovery (\%)}
        & \textbf{Chance Lift} \\
        \midrule
        DINOv2
        & $9.80 \pm 1.37$
        & $48\times$ \\
        CLIP
        & $10.24 \pm 1.66$
        & $50\times$ \\
        DeiT
        & $9.60 \pm 1.20$
        & $47\times$ \\
        \midrule
        Uniform chance
        & $0.21$
        & $1\times$ \\
        \bottomrule
    \end{tabular}

    \vspace{2mm}

    \caption{
    LoRA-rank recovery (\%) under model and
    data shifts. All predictors use the original
    shadow bank; aware/blind specifies the base
    checkpoint for victim fingerprints.
    Reported accuracies are best-of-four,
    selected using victim labels.
    Fixed-RF accuracies are 77.0/75.9/75.1\%
    (aware), 55.7/62.0/71.6\% (blind),
    60.0/50.8/61.7\% (base weights), and
    78.3/75.8/77.2\% (training domain);
    all are significant ($p\leq0.014$,
    permutation test).
    }\vspace{-2mm}
    \label{tab:transfer_rank}
    \small
    \setlength{\tabcolsep}{4pt}
    \begin{tabular}{@{}lccc@{}}
        \toprule
        \textbf{Victim setting}
        & \textbf{DINOv2}
        & \textbf{CLIP}
        & \textbf{DeiT} \\
        \midrule
        SD 2.1, aware
        & 78.3 & 75.9 & 75.4 \\
        SD 2.1, blind
        & 60.1 & 74.6 & 71.6 \\
        Different base weights
        & 70.8 & 69.4 & 69.4 \\
        Different training domain
        & 78.3 & 75.8 & 77.2 \\
        \midrule
        Uniform chance
        & 33.3 & 33.3 & 33.3 \\
        \bottomrule
    \end{tabular}

    \vspace{-6mm}
\end{wraptable}

\vspace{-2mm}
\paragraph{Transfer Results.}
Table~\ref{tab:transfer_rank} shows that
rank recovery remains statistically
significant across all evaluated shifts
and visual encoders. For SD v2.1,
architecture-aware recovery reaches
75.4--78.3\%. Without the correct
base checkpoint, DINOv2 accuracy
decreases from 78.3\% to 60.1\%,
while CLIP and DeiT retain 74.6\%
and 71.6\%, respectively.
Changing the base-model weights yields
69.4--70.8\% accuracy, while changing
the training domain yields 75.8--78.3\%.

Other hyperparameters exhibit less
consistent transfer. LoRA scaling
remains recoverable across the
architecture shift, whereas learning
rate and batch size are less robust.
These findings indicate that rank
fingerprints transfer across the
evaluated shifts, but do not establish
comparable generalization for the
complete training recipe. Detailed
results appear in
Appendix~\ref{app:transfer_results}.

\vspace{-3mm}
\paragraph{Feature-Block Transfer.}
Using the fixed 300-tree random forest,
excluding base-relative drift features
improves architecture-blind rank recovery
by 6.2--16.8 percentage points relative to
the full fingerprint under the same
classifier, reaching 72.5--77.8\%.
Pixel-only features retain 69.0\%
accuracy, indicating that rank
information transfers without
base-checkpoint knowledge
(Appendix~\ref{app:feature_block_transfer}).

\vspace{-3mm}
\paragraph{Transfer to SDXL.}
On 27 SDXL LoRA models, zero-shot
transfer from SD v1.5 shadows yields
37.0--40.7\% rank accuracy
(33.3\% chance; not significant).
In contrast, architecture-matched
SDXL shadows achieve 92.6\% accuracy
across all three encoders ($p=0.001$),
including on held-out learning-rate
and training-step combinations.
These exploratory results demonstrate
rank leakage on SDXL but limited
zero-shot architecture transfer
(Appendix~\ref{app:sdxl_transfer}).

\vspace{-3mm}
\subsection{Generalization to Disjoint Fine-Tuning Data}
\label{sec:disjoint_data}
\vspace{-2mm}
We examine whether recipe inference
requires access to the victim's exact
training images.

\vspace{-4mm}
\paragraph{Experimental Design.}
We train additional victims on a disjoint
Pok\'emon corpus, screened against the
shadow-model corpus using perceptual hashes
and DINOv2 embeddings. To isolate the
effect of training-data overlap, we
compare nine matched recipes across the
original and disjoint corpora, fixing
LoRA scaling at $\alpha=16$.

\vspace{-3mm}
\paragraph{Results.}
Rank recovery remains strong on disjoint
training data: DINOv2 and DeiT retain
100\% accuracy, while CLIP decreases
from 100\% to 91.1\%. All three results
are significant under permutation
testing ($p\leq0.0023$).
In contrast, learning-rate accuracy
decreases from 70.4--74.1\% to
44.4--53.3\%, with no significant
disjoint-corpus recovery ($p=0.341$).
These results indicate that exact
training-image overlap is unnecessary
for rank recovery in this controlled
same-domain setting, but do not
establish robust learning-rate transfer.
Detailed results appear in
Appendix~\ref{app:disjoint_data}.

\vspace{-3mm}
\subsection{Behavioral Fingerprint Ablation}
\label{sec:fingerprint_ablation}
\vspace{-2mm}
We investigate the contribution of the
seven fingerprint blocks using the
297-model collection, DINOv2 fingerprints,
and the fixed RF predictor.

\vspace{-2mm}
\paragraph{Individual Feature Blocks.}
Each block independently supports rank
recovery, with accuracies ranging from
78.9\% to 86.2\%, compared with 85.4\%
for the complete fingerprint. Notably,
the 12-dimensional color block achieves
86.2\%, while texture and output diversity
reach 82.8\% and 82.6\%, respectively.
These results show that rank information
is accessible even through pixel-level
statistics that require no learned
visual encoder.

\vspace{-3mm}
\paragraph{Encoder-Specific Features.}

Removing all 40 encoder-independent
dimensions leaves 38 encoder-specific
features, which achieve 82.9\%,
80.5\%, and 83.8\% LoRA-rank accuracy
for DINOv2, CLIP, and DeiT,
respectively, compared with
85.4\%, 85.0\%, and 85.7\%
using the full fingerprint.
All five recoverable hyperparameters
remain significantly above chance
($p\leq0.005$), indicating that
shared features do not solely explain
cross-encoder agreement
(Appendix~\ref{app:fingerprint_ablation}).

\vspace{-3mm}
\paragraph{Feature Redundancy.}
Removing any single block yields
84.0--86.3\% rank accuracy, indicating
that no individual block is essential
to the observed recovery performance.
Together, the individual-block and
leave-one-out experiments suggest
substantial predictive redundancy.
However, the strong performance of
color statistics does not establish
a causal relationship between LoRA
rank and image color. Detailed ablation
results appear in
Appendix~\ref{app:fingerprint_ablation}.

\vspace{-3mm}
\paragraph{Feature Utility Under Distribution Shift.}

Although color-only features achieve
86.2\% rank accuracy versus 85.4\%
for the full fingerprint
(Table~\ref{tab:fingerprint_ablation}),
the difference is not significant
(paired bootstrap, $p=0.43$).
For victims fine-tuned from different
base weights, color-only accuracy drops
to 36.1\% (not significantly above chance),
while the full fingerprint retains
50.8--61.7\%, both using the fixed
random forest.
Conversely, base-relative features
can impair architecture-blind transfer
when the reference checkpoint differs
from the victim's
(Table~\ref{tab:feature_block_transfer}).
Thus, feature utility depends on the
attack setting rather than
in-distribution accuracy alone.

\vspace{-3mm}
\subsection{Controlling for Adapter Drift}
\label{sec:drift_control}
\vspace{-2mm}
We examine whether recipe recovery
primarily reflects adapter-update
magnitude rather than broader
generation behavior.

\vspace{-3mm}
\paragraph{Experimental Design.}
Using DINOv2 fingerprints, we first
evaluate three controls: prediction
from adapter norms alone, recovery
within groups stratified by $\|B\|$,
and recovery after regressing
$\log\|B\|$ out of the behavioral
features.

Because $\|B\|$ is not invariant
to reciprocal rescaling of the LoRA
factors, we additionally control for
the effective update
$\Delta W_{\ell}=(\alpha/r)B_{\ell}A_{\ell}$.
We match rank-4/16/64 models by
$\|\Delta W\|_F
=(\sum_{\ell}\|\Delta W_{\ell}\|_F^2)^{1/2}$,
using a 0.15-decade caliper.
This yields 64 matched triplets
(192 models). Adapter statistics are used only
for these controls and remain
inaccessible to the black-box attacker.

\vspace{-2mm}
\paragraph{Results.}
Adapter norms alone identify LoRA
rank with 99.9\% accuracy, but this
does not establish that behavioral
recovery depends on update magnitude.
Within drift-stratified groups,
behavioral rank accuracy remains
between 78.8\% and 88.7\%.
Residualization reduces rank accuracy
from 85.4\% to 82.7\%.
Detailed results for these controls
appear in Appendix~\ref{app:drift_control}
and Table~\ref{tab:drift_control}.

After matching effective-update norms,
behavioral rank recovery remains at
85.2\% ($p=0.001$) on 192 models,
versus 85.4\% on the original 297.
On the matched cohort, update norm
alone achieves 44.4\%, rising to
52.9\% when combined with other recipe
components. Behavioral fingerprints
outperform this combined control by
32.3 percentage points (95\% CI:
25.4--39.3), demonstrating substantial
rank information beyond effective-update
magnitude and other measured recipe
components within the matched cohort
(Appendix~\ref{app:matched_norm},
Table~\ref{tab:matched_update_norm}).

\vspace{-3mm}
\subsection{Query Efficiency and Inference-Condition Sensitivity}
\label{sec:query_inference}

\vspace{-2mm}
\paragraph{Query Efficiency.}
We evaluate reduced probing budgets
by varying prompts and images per
prompt independently. With 96 prompts,
reducing images per prompt from eight
to one lowers DINOv2 rank accuracy
from 85.4\% to 84.0\% and scaling
from 72.8\% to 66.6\%, while learning
rate, batch size, and training-step
recovery remain comparable.

With one image per prompt, reducing
the budget to eight prompts yields
$82.9\%\pm1.1\%$ rank accuracy across
20 prompt-subset replicates.
This result uses the highest-performing
evaluated predictor under pooled
model-level cross-validation.

With a fixed 300-tree random forest,
eight prompts yield $82.6\%\pm1.1\%$
rank accuracy, versus $82.9\%\pm1.1\%$
under predictor selection.
On 135 independently held-out victims,
accuracy reaches $78.0\%\pm2.7\%$
with eight prompts, versus 77.9\% with the full protocol
(96 prompts, eight images each).
All 20 eight-prompt subsets achieve
significant rank recovery ($p\leq0.001$).
Scaling is more budget-sensitive,
dropping from 67.9\% to
$59.6\%\pm4.5\%$
(Appendices~\ref{app:seed_budget}
and~\ref{app:prompt_budget}).

\vspace{-2mm}
\paragraph{Inference-Condition Sensitivity.}
We evaluate rank recovery on 135
independently held-out victims under
changes to the sampler, inference
steps, and classifier-free guidance.
Table~\ref{tab:inference_shift}
shows that changing the sampler or
inference-step count preserves
67.4--73.3\% rank accuracy in the
blind setting, compared with 77.9\%
without an inference shift. Reducing guidance from 7.5 to 5.0
decreases accuracy to 51.0\% in the
blind setting. Matching the victim's
inference configuration partially
restores accuracy to 63.0\%.
Increasing guidance to 12.0 instead
preserves approximately the original
recovery accuracy. 

These results indicate that rank
leakage persists under the evaluated
inference changes but is particularly
sensitive to reduced guidance.
Additional cross-encoder and
reference-matching analyses appear
in Appendix~\ref{app:inference_cross_encoder}. 
Feature-block analysis shows that reduced
guidance substantially lowers rank-4 recall
from base-drift features, while cross-prompt
consistency and colour features retain
high recall when evaluated independently
(Appendix~\ref{app:guidance_feature_blocks}).


\vspace{-3mm}
\paragraph{Seed-Independent Recovery.}

Without inference-seed control,
DINOv2 achieves $77.5\%\pm0.6\%$
LoRA-rank recovery, demonstrating
that rank leakage persists without
seed alignment
(Appendix~\ref{app:seed_independent}).

\vspace{-3mm}
\subsection{Deployment-Level Defenses}
\label{sec:deployment_defenses}
\vspace{-2mm}
We examine two deployment-level
defenses: query restrictions and
output perturbations.

\vspace{-3mm}
\paragraph{Query Restrictions.}

Significant rank recovery across all
20 eight-prompt subsets on independently
held-out victims suggests that strict
query limits alone offer limited protection
against rank inference. However, other
hyperparameters, particularly LoRA scaling,
are more sensitive to reduced budgets
(Appendix~\ref{app:prompt_budget}).


\vspace{-3mm}
\paragraph{Output Perturbations.}
We evaluate 19 output-perturbation settings
across Gaussian noise, JPEG compression,
color quantization, and spatial downscaling
on 135 held-out victims.
Using the pre-specified 300-tree random
forest, non-adaptive rank accuracy
decreases from 77.9\% to 46.2\%
under the strongest downscaling,
51.6\% under quantization, and
48.9\% under JPEG compression,
while Gaussian noise retains 75.1\%.
Rank accuracy remains above the 33.3\%
uniform-chance level at the strongest
setting of every transformation.

We further evaluate a defense-aware
attacker that applies the same
perturbations to its 162 shadow-model
outputs and retrains its predictor.
Using the same fixed random forest,
adaptive rank recovery reaches
79.4--80.7\% across the four
evaluated perturbations, compared
with 77.9\% without defenses.
These results suggest that the
non-adaptive reductions largely
reflect train--test distribution
mismatch rather than effective
suppression of rank leakage.

Detailed results appear in
Appendix~\ref{app:deployment_defenses}.

\vspace{-3mm}
\paragraph{Shadow-Model Cost and Scaling.}

LoRA-rank recovery retains over 90\%
of its full-bank above-chance performance
using only 25 shadow models
(Appendix~\ref{app:shadow_scaling}).

\vspace{-4mm}
\section{Discussion}
\label{sec:discussion}
\vspace{-4mm}
Our findings show that fine-tuning recipes
leave recoverable behavioral fingerprints,
with LoRA rank exhibiting the strongest
and most consistent leakage across unseen
ranks, model architectures, base weights,
and training data. Other hyperparameters
are less consistently recovered, and joint
recipe recovery remains challenging.
Feature ablations and adapter-drift
controls suggest that rank leakage is
not fully explained by measured update
magnitude, although they do not establish
a causal mechanism. Our evaluation assumes
a controlled LoRA training grid, a known
base checkpoint, auxiliary training data,
and independently trained shadows;
generalization to arbitrary proprietary
models remains unestablished. 
On SDXL, rank leakage persists with
architecture-matched shadows, but
zero-shot transfer from SD v1.5 does
not achieve significant exact-rank recovery.
Fingerprints also distinguish LoRA from
full fine-tuning, although hyperparameter
recovery under full fine-tuning remains
untested. None of the evaluated output perturbations
reduced rank recovery below the undefended
level for a defense-aware attacker,
 while the effectiveness
of randomized or training-time defenses
without sacrificing generation quality
remains open.

\vspace{-4mm}
\section{Conclusion}
\label{sec:conclusion}
\vspace{-4mm}
We investigated training-recipe leakage
in fine-tuned text-to-image diffusion models
using behavioral fingerprints extracted
solely from generated images. Across 297
LoRA models, we found that hidden
hyperparameters are partially recoverable,
with LoRA rank exhibiting the strongest
and most consistent signal. Our evaluations
of joint recovery, unseen ranks,
distribution shifts, query efficiency,
and deployment-level defenses reveal
both the persistence and limitations
of this leakage. These findings demonstrate
that black-box generation interfaces can
reveal information about otherwise hidden
fine-tuning configurations, motivating
further research into protecting
training-recipe confidentiality.

\vspace{-2mm}
\section*{AI Use Statement}
\vspace{-2mm}
We used large language models (e.g., ChatGPT and
Writefull) solely for language polishing, improving
tone, and checking grammar. Grammarly was also used
for grammar correction. All research ideas,
experiments, analyses, and technical content were
developed by the authors, who take full
responsibility for the manuscript.

\vspace{-2mm}
\section*{Ethics Statement}
\vspace{-2mm}
This work investigates the leakage of fine-tuning
hyperparameters from text-to-image diffusion models
through black-box access. Our experiments use
independently fine-tuned models, publicly available
pretrained checkpoints, and controlled evaluation
settings. No human subjects or private user data
were involved. Although the proposed attack could
potentially expose proprietary training
configurations, our objective is to characterize
this security risk and motivate stronger defenses
for deployed generative models. We evaluate
deployment-level defenses and acknowledge the
limitations of the proposed approach. We adhere
to the ICLR Code of Ethics and present our findings
to advance research on training-recipe
confidentiality.

\vspace{-2mm}
\section*{Reproducibility Statement}
\vspace{-2mm}
The main paper details the threat model,
shadow-model construction, behavioral
fingerprinting, and inference framework.
The appendix provides training configurations, feature definitions, evaluation protocols,
statistical analyses, and additional results.
Implementation code, configuration files,
and experiment scripts are available in
an anonymized repository at
\url{https://anonymous.4open.science/r/Hyperparam-Leakage-D5DB/}.

\section*{Acknowledgments}

This work was supported in part by the U.S. National
Science Foundation (NSF) under grants CNS-2117785, CMMI-2510512, and CNS-2231682. Computational resources were
provided by the Louisiana Optical Network
Infrastructure (LONI).

\bibliography{iclr2027_conference}

@inproceedings{wang2018stealing,
  title     = {Stealing Hyperparameters in Machine Learning},
  author    = {Wang, Binghui and Gong, Neil Zhenqiang},
  booktitle = {2018 IEEE Symposium on Security and Privacy (SP)},
  pages     = {36--52},
  year      = {2018},
  publisher = {IEEE}
}

@inproceedings{wang2025lorapro,
  title     = {{LoRA-Pro}: Are Low-Rank Adapters Properly Optimized?},
  author    = {Wang, Zhengbo and Liang, Jian and He, Ran and Wang, Zilei and Tan, Tieniu},
  booktitle = {International Conference on Learning Representations},
  year      = {2025}
}

@inproceedings{yen2025lorarite,
  title     = {{LoRA} Done {RITE}: Robust Invariant Transformation Equilibration
               for {LoRA} Optimization},
  author    = {Yen, Jui-Nan and Si, Si and Meng, Zhao and Yu, Felix and
               Duvvuri, Venkata Sai Surya Subramanyam and Dhillon, Inderjit
               and Hsieh, Cho-Jui and Kumar, Sanjiv},
  booktitle = {International Conference on Learning Representations},
  year      = {2025}
}

@inproceedings{hu2022lora,
  title     = {{LoRA}: Low-Rank Adaptation of Large Language Models},
  author    = {Hu, Edward J. and Shen, Yelong and Wallis, Phillip and
               Allen-Zhu, Zeyuan and Li, Yuanzhi and Wang, Shean and
               Wang, Lu and Chen, Weizhu},
  booktitle = {International Conference on Learning Representations},
  year      = {2022}
}

@inproceedings{ho2020denoising,
  title     = {Denoising Diffusion Probabilistic Models},
  author    = {Ho, Jonathan and Jain, Ajay and Abbeel, Pieter},
  booktitle = {Advances in Neural Information Processing Systems},
  volume    = {33},
  pages     = {6840--6851},
  year      = {2020}
}

@inproceedings{rombach2022highresolution,
  title     = {High-Resolution Image Synthesis with Latent Diffusion Models},
  author    = {Rombach, Robin and Blattmann, Andreas and Lorenz, Dominik and
               Esser, Patrick and Ommer, Bj{\"o}rn},
  booktitle = {Proceedings of the IEEE/CVF Conference on Computer Vision and Pattern Recognition},
  pages     = {10684--10695},
  year      = {2022}
}

@inproceedings{saharia2022photorealistic,
  title     = {Photorealistic Text-to-Image Diffusion Models with Deep Language Understanding},
  author    = {Saharia, Chitwan and Chan, William and Saxena, Saurabh and
               Li, Lala and Whang, Jay and Denton, Emily L. and
               Ghasemipour, Seyed Kamyar Seyed and Gontijo-Lopes, Raphael and
               Karagol Ayan, Burcu and Salimans, Tim and Ho, Jonathan and
               Fleet, David J. and Norouzi, Mohammad},
  booktitle = {Advances in Neural Information Processing Systems},
  volume    = {35},
  pages     = {36479--36494},
  year      = {2022}
}

@inproceedings{tramer2016stealing,
  title     = {Stealing Machine Learning Models via Prediction {APIs}},
  author    = {Tram{\`e}r, Florian and Zhang, Fan and Juels, Ari and
               Reiter, Michael K. and Ristenpart, Thomas},
  booktitle = {25th USENIX Security Symposium (USENIX Security 16)},
  pages     = {601--618},
  year      = {2016},
  publisher = {USENIX Association}
}

@inproceedings{carlini2023extracting,
  title     = {Extracting Training Data from Diffusion Models},
  author    = {Carlini, Nicholas and Hayes, Jamie and Nasr, Milad and
               Jagielski, Matthew and Sehwag, Vikash and Tram{\`e}r, Florian and
               Balle, Borja and Ippolito, Daphne and Wallace, Eric},
  booktitle = {32nd USENIX Security Symposium (USENIX Security 23)},
  pages     = {5253--5270},
  year      = {2023},
  publisher = {USENIX Association}
}

@inproceedings{li2025blackboxmia,
  title     = {Towards Black-Box Membership Inference Attack for Diffusion Models},
  author    = {Li, Jingwei and Dong, Jing and He, Tianxing and Zhang, Jingzhao},
  booktitle = {Proceedings of the 42nd International Conference on Machine Learning},
  volume    = {267},
  series    = {Proceedings of Machine Learning Research},
  pages     = {34271--34287},
  year      = {2025},
  publisher = {PMLR}
}

@inproceedings{wang2024property,
  title     = {Property Existence Inference against Generative Models},
  author    = {Wang, Lijin and Wang, Jingjing and Wan, Jie and Long, Lin and
               Yang, Ziqi and Qin, Zhan},
  booktitle = {33rd USENIX Security Symposium (USENIX Security 24)},
  pages     = {2423--2440},
  year      = {2024},
  publisher = {USENIX Association}
}

@inproceedings{wen2023treerings,
  title     = {Tree-Rings Watermarks: Invisible Fingerprints for Diffusion Images},
  author    = {Wen, Yuxin and Kirchenbauer, John and Geiping, Jonas and
               Goldstein, Tom},
  booktitle = {Advances in Neural Information Processing Systems},
  volume    = {36},
  year      = {2023}
}

@inproceedings{xu2024adversarialfingerprinting,
  title     = {United We Stand, Divided We Fall:
               Fingerprinting Deep Neural Networks via Adversarial Trajectories},
  author    = {Xu, Tianlong and Wang, Chen and Liu, Gaoyang and Yang, Yang and
               Peng, Kai and Liu, Wei},
  booktitle = {Advances in Neural Information Processing Systems},
  volume    = {37},
  year      = {2024}
}

@inproceedings{duan2023diffusion,
  title={Are diffusion models vulnerable to membership inference attacks?},
  author={Duan, Jinhao and Kong, Fei and Wang, Shiqi and Shi, Xiaoshuang and Xu, Kaidi},
  booktitle={International Conference on Machine Learning},
  pages={8717--8730},
  year={2023},
  organization={PMLR}
}

@inproceedings{tang2024membership,
  title     = {Membership Inference Attacks on Diffusion Models via Quantile Regression},
  author    = {Tang, Shuai and Wu, Steven and Aydore, Sergul and
               Kearns, Michael and Roth, Aaron},
  booktitle = {Proceedings of the 41st International Conference on Machine Learning},
  series    = {Proceedings of Machine Learning Research},
  volume    = {235},
  pages     = {47819--47829},
  year      = {2024},
  publisher = {PMLR}
}

@inproceedings{pang2025blackbox,
  title     = {Black-box Membership Inference Attacks against Fine-tuned Diffusion Models},
  author    = {Pang, Yan and Wang, Tianhao},
  booktitle = {Network and Distributed System Security Symposium},
  year      = {2025}
}

@inproceedings{ganju2018property,
  title={Property inference attacks on fully connected neural networks using permutation invariant representations},
  author={Ganju, Karan and Wang, Qi and Yang, Wei and Gunter, Carl A and Borisov, Nikita},
  booktitle={Proceedings of the 2018 ACM SIGSAC conference on computer and communications security},
  pages={619--633},
  year={2018}
}

@inproceedings{zhang2021leakage,
  title={Leakage of dataset properties in $\{$Multi-Party$\}$ machine learning},
  author={Zhang, Wanrong and Tople, Shruti and Ohrimenko, Olga},
  booktitle={30th USENIX security symposium (USENIX Security 21)},
  pages={2687--2704},
  year={2021}
}

@article{asnani2023reverse,
  title={Reverse engineering of generative models: Inferring model hyperparameters from generated images},
  author={Asnani, Vishal and Yin, Xi and Hassner, Tal and Liu, Xiaoming},
  journal={IEEE Transactions on Pattern Analysis and Machine Intelligence},
  volume={45},
  number={12},
  pages={15477--15493},
  year={2023},
  publisher={IEEE}
}

@article{guo2024tracing,
  title={Tracing hyperparameter dependencies for model parsing via learnable graph pooling network},
  author={Guo, Xiao and Asnani, Vishal and Liu, Sijia and Liu, Xiaoming},
  journal={Advances in Neural Information Processing Systems},
  volume={37},
  pages={116899--116932},
  year={2024}
}
\bibliographystyle{iclr2027_conference}

\appendix
\vspace{-2mm}
\section{Shadow-Model Bank and Training Details}
\label{app:shadow_bank}
\vspace{-2mm}
\subsection{Main Recipe Grid and Bank Composition}
\label{app:recipe_grid}

Our primary evaluation comprises 297 successfully trained LoRA models
spanning six recipe dimensions: LoRA rank, LoRA scaling factor
$\alpha$, learning rate, batch size, fine-tuning steps, and LoRA
dropout. Table~\ref{tab:recipe_grid} reports the candidate values
and their empirical frequencies. Class indices follow the numerical
ordering shown in the table.

\begin{table}[t]
    \centering
    \caption{Training-recipe grid used in the primary LoRA
    evaluation. Counts indicate the number of models at each
    value among the 297 successfully trained models.}
    \label{tab:recipe_grid}
    \small
    \begin{tabular}{lcc}
        \toprule
        \textbf{Hyperparameter}
        & \textbf{Values (class order)}
        & \textbf{Models per class} \\
        \midrule
        LoRA rank
            & $\{4,16,64\}$ & $99/97/101$ \\
        LoRA $\alpha$
            & $\{8,16,32\}$ & $94/114/89$ \\
        Learning rate
            & $\{10^{-5},5{\times}10^{-5},10^{-4}\}$
            & $100/101/96$ \\
        Batch size
            & $\{1,4,8\}$ & $94/112/91$ \\
        Fine-tuning steps
            & $\{200,800,2000\}$ & $96/94/107$ \\
        LoRA dropout
            & $\{0,0.1\}$ & $163/134$ \\
        \bottomrule
    \end{tabular}
\end{table}

The 297 models are drawn from three independently constructed
banks. The first contains 27 models forming a full factorial
over learning rate, fine-tuning steps, and LoRA rank, with
$\alpha=16$, batch size $4$, and dropout $0$. The other
two banks contribute 135 successfully trained AdamW models
each. Their configurations originate from stratified draws
over the larger Cartesian recipe space, with the second draw
constructed to be disjoint from the first.

Stratified sampling approximately balances the marginal
distribution of each recipe dimension, limiting gains from
predicting a dominant class. Dropout is the least balanced
dimension, with 163 models at $0$ and 134 at $0.1$.
Its empirical majority-class baseline is therefore $54.9\%$,
which we report alongside the $50\%$ uniform-chance baseline.

We preserve the numerical ordering of each recipe dimension
when computing ordinal metrics, including adjacent-class
accuracy and mean class-index distance. LoRA ranks
$\{4,16,64\}$ correspond to class indices $\{0,1,2\}$
and are equally spaced in $\log_2$ space. This ordering
also motivates continuous prediction in log-rank space
during our off-grid evaluation.

\vspace{-2mm}
\subsection{Fine-Tuning and Generation Configuration}
\label{app:training_configuration}
\vspace{-2mm}

We construct the primary model collection using Stable
Diffusion v1.5. LoRA adapters are applied to the attention
projections \texttt{to\_q}, \texttt{to\_k},
\texttt{to\_v}, and \texttt{to\_out.0}.
Models are fine-tuned on 833 Pok\'emon images at
$512\times512$ resolution using half-precision
computation. Unless varied as part of the recipe grid,
the remaining training configuration is held fixed.

We evaluate each model using a fixed probe suite of
96 prompts and eight inference seeds,
\[
    \mathcal{S}=\{0,\ldots,7\},
\]
yielding 768 generated images per model under the full
probing configuration. Generation uses DPM-Solver++
with 30 inference steps and classifier-free guidance
scale $7.5$.

The same probing protocol is applied to training shadows
and held-out evaluation models. Separate robustness
experiments vary inference conditions to examine
sensitivity to the generation configuration.

\vspace{-2mm}
\subsection{Shadow-Model Cost and Scaling}
\label{app:shadow_scaling}

We vary the shadow-bank size over
$N\in\{25,50,75,100,125,150,162\}$.
For each size, we evaluate 20 nested,
rank-balanced subsets drawn from 162
shadow models, using a fixed 300-tree
random forest and 135 held-out victims.
Table~\ref{tab:shadow_scaling} reports
rank recovery across the three encoders.

\begin{table}[t]
    \centering
    \caption{
    LoRA-rank recovery accuracy (\%) as a function of
    shadow-bank size. Results are means over 20 replicates
    on 135 held-out victims.
    }
    \label{tab:shadow_scaling}
    \small
    \begin{tabular}{lccccccc}
        \toprule
        \textbf{Encoder}
        & \multicolumn{7}{c}{\textbf{Number of shadows}} \\
        \cmidrule(lr){2-8}
        & 25 & 50 & 75 & 100 & 125 & 150 & 162 \\
        \midrule
        DINOv2
            & 75.5 & 76.8 & 76.7 & 77.6
            & 78.4 & 78.3 & 78.4 \\
        CLIP
            & 74.9 & 76.0 & 76.5 & 77.0
            & 78.2 & 77.6 & 78.2 \\
        DeiT
            & 75.4 & 76.5 & 77.0 & 77.7
            & 78.7 & 78.6 & 78.6 \\
        \bottomrule
    \end{tabular}
\end{table}

With 25 shadows, rank recovery retains
92.6--93.7\% of the full-bank
above-chance accuracy. Paired
victim-level bootstrap confidence
intervals for the difference between
25 and 162 shadows include zero,
although this does not establish
equivalence. LoRA scaling and learning
rate reach the same 90\% threshold
at 75--100 shadows, training steps
at 125, and batch size at 150--162
shadows across encoders.

\paragraph{Computational Cost.}

On one NVIDIA A100 80GB GPU, median
per-shadow costs are 11.0 minutes for
fine-tuning, 7.4 minutes for generation,
and approximately 0.3 minutes for
feature extraction. A 25-shadow bank
therefore requires approximately
7.8 GPU-hours based on median costs.
The measured total for preparing all
297 shadows with DINOv2 features
is 116 GPU-hours. Shadow preparation
is a one-time offline cost; querying
each victim incurs additional cost.

\vspace{-2mm}
\section{Behavioral Fingerprint Details}
\label{app:fingerprint_details}
\vspace{-2mm}
\subsection{Probe Organization and Notation}
\label{app:fingerprint_notation}
\vspace{-2mm}
The behavioral fingerprint summarizes the generations
of one fine-tuned model into a 78-dimensional vector.

Let $P=96$ and $S=8$ denote
the numbers of probing prompts
and inference seeds, respectively.
Following the main text, let $E$
denote a frozen visual encoder
whose outputs are
$\ell_2$-normalized.
For a given fine-tuned model
$M_{\lambda_i}$, we write
\begin{equation}
    E_{p,s}
    =
    E\left(M_{\lambda_i}(p,s)\right)
    \in\mathbb{R}^{D},
\end{equation}
where $D$ is the embedding
dimension. The corresponding
base-model embedding is
\begin{equation}
    E^0_{p,s}
    =
    E\left(M_{\theta_0}(p,s)\right).
\end{equation}

The probe suite contains in-domain, near-domain,
and out-of-domain prompts, together with controlled
prompt perturbations. Depending on the feature block,
statistics are aggregated over the three individual
domains and their union:
\[
    \mathcal{D}_{\mathrm{agg}}
    =
    \{\mathrm{in},\mathrm{near},\mathrm{out},\mathrm{all}\}.
\]
Prompt-perturbation features additionally distinguish
synonym, shuffle, and typo perturbations.

The complete fingerprint is
\begin{equation}
    \mathbf{z}
    =
    [\mathbf{v}^{(1)}\|\mathbf{v}^{(2)}
    \|\cdots\|\mathbf{v}^{(7)}]
    \in\mathbb{R}^{78},
\end{equation}
with block dimensions
\[
    8+8+14+20+8+8+12=78.
\]

Table~\ref{tab:fingerprint_blocks} summarizes the
seven feature blocks.

\begin{table*}[t]
    \centering
    \caption{Composition of the 78-dimensional behavioral
    fingerprint. Embedding-space distances use cosine
    distance. Statistics are aggregated over the
    controlled probe suite and inference seeds.}
    \label{tab:fingerprint_blocks}
    \small
    \begin{tabular}{clp{7.0cm}c}
        \toprule
        \textbf{Block}
        & \textbf{Signal}
        & \textbf{Construction}
        & \textbf{Dim.} \\
        \midrule

        $\mathbf{v}^{(1)}$
        & Base drift
        & Seed-matched cosine distance between
          fine-tuned and base-model generations;
          mean and standard deviation over four
          aggregation domains.
        & 8 \\

        $\mathbf{v}^{(2)}$
        & Output diversity
        & Mean pairwise cosine distance among
          generations of the same prompt;
          mean and standard deviation over
          four aggregation domains.
        & 8 \\

        $\mathbf{v}^{(3)}$
        & Perturbation sensitivity
        & Seed-matched cosine distance between
        perturbed prompts and their parents;
        mean and standard deviation over four
        perturbation groups and, separately,
        three prompt domains.
        & 14 \\

        $\mathbf{v}^{(4)}$
        & Texture
        & Laplacian variance, high-frequency FFT
          energy ratio, mean gradient magnitude,
          and histogram entropy; global mean
          and standard deviation, plus
          domain-specific means.
        & 20 \\

        $\mathbf{v}^{(5)}$
        & Text--image alignment
        & CLIP cosine similarity between each
          generated image and its prompt;
          mean and standard deviation over
          four aggregation domains.
        & 8 \\

        $\mathbf{v}^{(6)}$
        & Cross-prompt consistency
        & Cosine distance between prompt-level
          representations and their corresponding
          domain centroids; mean and standard
          deviation over four aggregation domains.
        & 8 \\

        $\mathbf{v}^{(7)}$
        & Color
        & Mean RGB channels, saturation, luminance
          mean, and luminance standard deviation;
          global mean and standard deviation
          of each statistic.
        & 12 \\

        \midrule
        \multicolumn{3}{r}{\textbf{Total}}
        & \textbf{78} \\
        \bottomrule
    \end{tabular}
\end{table*}

\vspace{-2mm}
\subsection{Embedding-Based Features}
\label{app:embedding_features}

\vspace{-2mm}
\paragraph{Base drift ($\mathbf{v}^{(1)}$).}

For every prompt and seed, we compute the cosine
distance between the fine-tuned model and the
base checkpoint:
\begin{equation}
    d_{\mathrm{base}}(p,s)
    =
    1-\langle E_{p,s},E^{0}_{p,s}\rangle.
\end{equation}
We calculate the mean and standard deviation
separately over the in-domain, near-domain,
out-of-domain, and combined prompt sets,
producing eight features.

\vspace{-2mm}
\paragraph{Output diversity ($\mathbf{v}^{(2)}$).}
For each prompt $p$, we measure output diversity
using the average pairwise cosine distance among
its $S$ generations:
\begin{equation}
    d_{\mathrm{div}}(p)
    =
    \frac{2}{S(S-1)}
    \sum_{s<s'}
    \left(
        1-\langle E_{p,s},E_{p,s'}\rangle
    \right).
\end{equation}
The mean and standard deviation of
$d_{\mathrm{div}}$ over each of the four
aggregation domains yield eight features.

\vspace{-2mm}
\paragraph{Prompt-perturbation sensitivity
($\mathbf{v}^{(3)}$).}

Each perturbed prompt is associated with
an unmodified parent prompt. For a child--parent
pair $(p_c,p_r)$, we calculate the seed-matched
cosine distance
\begin{equation}
    d_{\mathrm{pert}}(p_c,p_r,s)
    =
    1-\langle E_{p_c,s},E_{p_r,s}\rangle.
\end{equation}

We aggregate these distances using their mean
and standard deviation over four perturbation
groups: synonym, shuffle, typo, and all
perturbations. This produces eight features.
We additionally calculate the mean and standard
deviation within the in-domain, near-domain,
and out-of-domain prompt groups, contributing
six more features. The resulting block contains
14 dimensions.

\vspace{-2mm}
\paragraph{Text--image alignment
($\mathbf{v}^{(5)}$).}

For each generated image $x_{p,s}$ and
its corresponding prompt $p$, we compute
\begin{equation}
    a(p,s)
    =
    \cos\!\left(
        E_{\mathrm{CLIP}}^{\mathrm{img}}(x_{p,s}),
        E_{\mathrm{CLIP}}^{\mathrm{text}}(p)
    \right).
\end{equation}
We calculate the mean and standard deviation
over each of the four aggregation domains,
producing eight features.

This block uses CLIP image and text encoders
regardless of the visual encoder selected
for the other embedding-based blocks.

\vspace{-2mm}
\paragraph{Cross-prompt consistency
($\mathbf{v}^{(6)}$).}

For each prompt, we average its
$\ell_2$-normalized image embeddings
over inference seeds to obtain a
prompt-level representation.
Within each aggregation domain,
we compute the centroid of these
representations. We then calculate
the cosine distance between each
prompt-level representation and
its corresponding domain centroid.

The mean and standard deviation of these
distances over each of the four aggregation
domains produce eight features.

\vspace{-2mm}
\subsection{Pixel-Space Features}
\label{app:pixel_features}
\vspace{-2mm}
Two fingerprint blocks are computed directly
from generated pixels and require no learned
visual encoder. Texture features
$\mathbf{v}^{(4)}$ contribute 20 dimensions,
while color features $\mathbf{v}^{(7)}$
contribute 12 dimensions.

\vspace{-2mm}
\paragraph{Texture ($\mathbf{v}^{(4)}$).}

Let $H$ and $W$ denote image
height and width, respectively,
and let $R$, $G$, and $B$
denote the red, green, and blue
pixel intensities on the
$0$--$255$ scale.
We compute grayscale luminance as
\begin{equation}
    Y=0.299R+0.587G+0.114B.
\end{equation}
For every generated image, we compute
four statistics:

\begin{itemize}

    \item \textbf{Laplacian variance:}
    The variance of the four-neighbor
    discrete Laplacian of $Y$.

    \item \textbf{High-frequency energy ratio:}
    The fraction of two-dimensional Fourier
    power lying outside a centered disk
    of radius $\min(H,W)/8$.

    \item \textbf{Gradient magnitude:}
    The image-wide mean of
    $\sqrt{g_x^2+g_y^2}$, where $g_x$
    and $g_y$ are spatial luminance
    gradients.

    \item \textbf{Histogram entropy:}
    The Shannon entropy, in bits, of
    the 256-bin grayscale histogram.

\end{itemize}

For each statistic, we retain its global
mean and standard deviation, yielding
eight dimensions. We additionally retain
its mean within each of the three prompt
domains, contributing another 12 dimensions.
Thus,
\[
    \mathbf{v}^{(4)}\in\mathbb{R}^{20}.
\]

\vspace{-2mm}
\paragraph{Color ($\mathbf{v}^{(7)}$).}

Each generated image contributes six
statistics: mean red, mean green, mean
blue, saturation, luminance mean, and
luminance standard deviation.

We calculate saturation per pixel as
\begin{equation}
    \mathrm{sat}
    =
    \frac{
        \max(R,G,B)-\min(R,G,B)
    }{
        \max(R,G,B)
    }.
\end{equation}
For pixels with a zero-valued denominator,
we define saturation as zero. We then
average saturation over the image.

Luminance uses the same definition of
$Y$ introduced above. The mean and
standard deviation of each of the six
image-level statistics across the probe
suite produce
\[
    \mathbf{v}^{(7)}\in\mathbb{R}^{12}.
\]

\vspace{-2mm}
\subsection{Visual Encoders}
\label{app:visual_encoders}
\vspace{-2mm}
We construct the embedding-based fingerprint
components using frozen visual encoders.
No encoder is fine-tuned on recipe labels
or victim outputs.

We independently instantiate the
fingerprinting pipeline using DINOv2,
CLIP, and DeiT representations. The same
encoder is used for training-shadow
and held-out victim fingerprints within
each experiment.

Text--image alignment always uses CLIP,
regardless of the visual encoder used
for the remaining embedding-based blocks.

The pixel-space blocks
$\mathbf{v}^{(4)}$ and $\mathbf{v}^{(7)}$
remain identical across encoder choices.

Consequently, 40 of the 78 fingerprint
dimensions are shared across encoder
configurations: 32 pixel-space dimensions
and eight text--image alignment dimensions
computed using a fixed CLIP model.
The remaining 38 dimensions depend on
the selected visual encoder.

\vspace{-2mm}
\section{Additional Evaluation Details}
\label{app:evaluation_details}
\vspace{-2mm}
\subsection{Predictor Configurations}
\vspace{-2mm}
We evaluate five predictors on the same
78-dimensional behavioral fingerprints.

The random forest uses 300 trees with a fixed
random seed of 42. XGBoost uses 200 estimators,
a maximum tree depth of 3, a learning rate of
0.1, and histogram-based tree construction.
Logistic regression uses a regularization
parameter of $C=1.0$ and a maximum of
2,000 optimization iterations.

We additionally evaluate two multi-head
neural networks. MLP-Shared uses a shared
representation with separate prediction
heads for the six hyperparameters.
MLP-Split uses decoupled per-head branches
and PCGrad to address conflicting gradients
during multi-task optimization.

The three conventional classifiers are
trained separately for each hyperparameter.
The neural predictors are trained jointly
across hyperparameter heads.

\vspace{-2mm}
\subsection{Cross-Validation and Baselines}
\vspace{-2mm}
All predictors use the same model-level
cross-validation protocol: three stratified
folds repeated ten times, with stratification
by LoRA rank. Feature standardization is
estimated using the training portion of
each fold and then applied to the
corresponding held-out models.

The uniform baseline samples each candidate
hyperparameter value with equal probability.
The majority-class baseline predicts the
most frequent class in each training fold.
The stratified baseline samples predictions
according to the training-fold class
distribution. Both empirical baselines
are evaluated using the same repeated
cross-validation splits as the predictors.

For each repeat, we aggregate predictions
across its three held-out folds to calculate
accuracy. We report the mean and standard
deviation across the ten repetitions.

\subsection{Comparison with Model Parsing}
\label{app:model_parsing}

We compare our behavioral fingerprinting
approach with the model-parsing framework
of Asnani et al.~\citep{asnani2023reverse}.
We adapt the authors' official FEN+PN
implementation to predict our six
fine-tuning hyperparameters.

The comparison uses the same 297 LoRA
models, 96 prompts and eight seeds per
model (768 images), and identical
three-fold, ten-repeat model-level
cross-validation splits. All training,
validation, and test partitions are
disjoint at the model level.

We retain the original fingerprint
extraction network, fingerprint losses,
and parsing-network architecture.
We replace the original architecture
and loss prediction heads with six
recipe-prediction heads and remove
hierarchical gating, which does not
apply to our independently varied
hyperparameters. Class weights are
computed from training models only,
and checkpoint selection uses an inner
model-level validation split.
Image-level predictions are averaged
to obtain model-level predictions.

\begin{table}[t]
\centering
\caption{
Comparison with the adapted model-parsing
method of Asnani et al.
Hyperparameter recovery accuracy (\%)
under identical model-level cross-validation
splits and query budgets.
Bold indicates the highest accuracy per row.
An asterisk denotes a significant improvement
of our full method over FEN+PN after
Benjamini--Hochberg correction.
}
\label{tab:model_parsing_comparison}
\small
\setlength{\tabcolsep}{4pt}
\begin{tabular}{lcccc}
\toprule
\textbf{Hyperparameter}
& \textbf{Chance}
& \textbf{Ours}
& \textbf{Base-free}
& \textbf{FEN+PN} \\
\midrule
LoRA rank
& 33.3 & $85.4^{*}$ & $\mathbf{86.3}$ & 79.2 \\
LoRA scaling
& 33.3 & $72.8^{*}$ & $\mathbf{74.2}$ & 64.2 \\
Learning rate
& 33.3 & $\mathbf{54.4}$ & 54.3 & 51.0 \\
Batch size
& 33.3 & $\mathbf{49.4}^{*}$ & $\mathbf{49.4}$ & 40.0 \\
Training steps
& 33.3 & $55.9^{*}$ & $\mathbf{56.4}$ & 51.8 \\
LoRA dropout
& 50.0 & $\mathbf{55.0}$ & 54.2 & 54.1 \\
\bottomrule
\end{tabular}
\end{table}

Table~\ref{tab:model_parsing_comparison}
shows that our full pipeline outperforms
the adapted FEN+PN baseline on LoRA rank,
scaling, training steps, and batch size
after Benjamini--Hochberg correction.
Differences in learning rate and dropout
are not statistically significant.

The base-free variant excludes the
base-relative and seed-paired feature
blocks, removing the need for reference
base-model queries. Its performance
remains comparable to the full fingerprint,
indicating that the advantage over
FEN+PN does not depend on access to
base-model generations.

This comparison evaluates complete
inference pipelines. It does not isolate
the relative quality of their fingerprint
representations.

\vspace{-2mm}
\subsection{Joint Recovery Evaluation}
\label{app:joint_details}
\vspace{-2mm}
We evaluate joint recovery using six
separate fixed 300-tree random forests.
Their out-of-fold predictions are
aligned by model and repetition across
identical cross-validation splits.

For model $i$, let $\lambda_i$ denote
its true recipe and $\hat{\lambda}_i$
its predicted recipe. Exact joint
recovery is defined as
\begin{equation}
    A_{\mathrm{joint}}
    =
    \frac{1}{N}
    \sum_{i=1}^{N}
    \mathbb{I}
    \left[
        \hat{\lambda}_i=\lambda_i
    \right],
    \label{eq:joint_accuracy}
\end{equation}
where $N$ is the number of held-out
predictions in one evaluation repetition.
We report the mean and standard
deviation across ten repetitions.

The recipe grid contains five
three-class hyperparameters and one
binary hyperparameter. Under independent,
uniform guessing, the probability
of exactly recovering the complete
recipe is
\begin{equation}
    P_{\mathrm{chance}}
    =
    \frac{1}{3^5 \times 2}
    =
    \frac{1}{486}
    \approx 0.21\%.
    \label{eq:joint_chance}
\end{equation}
This theoretical probability serves
as the reference for the chance-lift
values reported in the main paper.

\vspace{-2mm}
\subsection{Permutation Testing}
\label{app:permutation_details}
\vspace{-2mm}
We perform label-permutation tests to examine
whether recovery accuracy exceeds the level
expected when the relationship between
fingerprints and hyperparameter labels
is disrupted.

For each predictor and hyperparameter, we
randomly permute the corresponding labels
across models and repeat the three-fold
evaluation. The observed and permuted
statistics are pooled out-of-fold
accuracies from a single three-fold pass,
rather than the ten-repeat estimates
reported in the main results table.

The empirical permutation probability is
computed as
\begin{equation}
p =
\frac{
1+\sum_{b=1}^{B}
\mathbb{I}(T_b \geq T_{\mathrm{obs}})
}{B+1},
\end{equation}
where $B=1000$, $T_{\mathrm{obs}}$ denotes
the observed accuracy, and $T_b$ denotes
the accuracy obtained from permutation $b$.

We apply Benjamini--Hochberg correction
across the six hyperparameter heads
separately for each predictor and
visual encoder. Because predictor
selection is not included within the
permutation procedure, these adjusted
$q$-values do not constitute a
selection-adjusted significance test
for the best-of-five results.

For the DINOv2 dropout experiment, the
adjusted $q$-values are 0.101 for RF,
0.025 for XGBoost, 0.043 for logistic
regression, 0.395 for MLP-Shared,
and 0.102 for MLP-Split.
This variation motivates reporting
both the individual predictor results
and the fixed-RF reference.

For the disjoint-data experiment in
Table~\ref{tab:disjoint_data}, we use a
separate fixed-prediction permutation test.
We permute the nine victims' labels
against predictions from the first seeded
classifier fit, without retraining,
using 10,000 permutations and the
add-one correction. Reported accuracies
are averaged over five seeded fits,
whereas permutation $p$-values correspond
to the first fit.

\vspace{-2mm}
\subsection{Off-Grid Rank Error Distribution}
\label{app:offgrid_rank}
\vspace{-2mm}

As shown in Table~\ref{tab:offgrid_errors},
the median absolute error is 0.60
$\log_2$ units, corresponding to a
multiplicative factor of approximately
1.5. Approximately 77\% of predictions
are within a factor of two of the
true rank, while the 90th-percentile
error corresponds to a factor of 2.5.
The largest observed error corresponds
to a factor of 2.6.
Rank 24 exhibits positive bias,
whereas rank 32 exhibits negative bias,
consistent with the non-monotonicity
observed in the interpolation analysis.
CLIP and DeiT exhibit similar error
distributions.

\begin{table}[t]
    \centering
    \caption{
    Off-grid rank prediction errors using
    DINOv2 fingerprints. Each unseen rank
    contains eight independently trained
    victims. Bias denotes the mean signed error;
    all remaining error statistics are
    absolute differences in $\log_2$-rank units.
    }
    \label{tab:offgrid_errors}
    \small
    \begin{tabular}{cccccc}
        \toprule
        \textbf{True rank}
        & \textbf{Bias}
        & \textbf{Median}
        & \textbf{75th}
        & \textbf{90th}
        & \textbf{Max} \\
        \midrule
        6  & +0.18 & 0.57 & 1.27 & 1.33 & 1.35 \\
        8  & -0.03 & 0.81 & 0.89 & 0.98 & 1.01 \\
        12 & +0.01 & 0.33 & 0.62 & 0.79 & 1.18 \\
        24 & +0.42 & 0.75 & 1.38 & 1.39 & 1.40 \\
        32 & -0.20 & 0.99 & 1.00 & 1.02 & 1.03 \\
        48 & -0.13 & 0.41 & 0.50 & 0.95 & 1.38 \\
        \midrule
        All & +0.04 & 0.60 & 1.00 & 1.33 & 1.40 \\
        \bottomrule
    \end{tabular}
\end{table}

\vspace{-2mm}
\paragraph{Analysis of the Rank-24/32 Inversion.}

We further investigate the decrease in
$P(r=64)$ at true rank 32.
The off-grid victims exhibit differences
in LoRA scaling: four of eight rank-24
victims have $\alpha=8$, whereas four
rank-32 victims have $\alpha=32$.
Within-rank analysis reveals a negative
association between scaling and
$P(r=64)$ ($r=-0.65$ to $-0.66$
across encoders; permutation $p<0.001$).
After stratifying by $\alpha$, the
rank-24/32 inversion disappears across
DINOv2, CLIP, and DeiT.
These observations suggest that
off-grid rank predictions are sensitive
to LoRA scaling rather than rank alone.

\vspace{-2mm}
\subsection{Detailed Results Under Model and Data Shifts}
\label{app:transfer_results}
\vspace{-2mm}
We report the complete hyperparameter recovery
results for the transfer experiments described
in Section~\ref{sec:cross_domain}.
All predictors are trained on the original
297-model shadow collection. The additional
victim models are excluded from attacker training.

\vspace{-2mm}
\paragraph{Cross-Architecture Transfer.}
Table~\ref{tab:architecture_transfer_full}
reports recovery on 138 Stable Diffusion v2.1
victims. The architecture-aware setting uses
the victim's base checkpoint when computing
the base-model reference features. The
architecture-blind setting retains the
attacker's Stable Diffusion v1.5 reference.
Both settings use the same trained predictors.

\begin{table*}[t]
\centering
\caption{
Hyperparameter recovery accuracy (\%) on
Stable Diffusion v2.1 victims.
Aware uses the victim's actual base
checkpoint, whereas blind uses the
original shadow-model base checkpoint.
Bold indicates the highest accuracy per
row within each evaluation setting.
An asterisk denotes significance after
Benjamini--Hochberg correction across
the six hyperparameters within each
evaluation setting. Accuracies are the highest observed across
four classifier families, selected using
victim labels. Significance markers are not adjusted for classifier selection.
}
\label{tab:architecture_transfer_full}
\small
\setlength{\tabcolsep}{5pt}
\begin{tabular}{lccccccc}
\toprule
\textbf{Hyperparameter}
& \textbf{Chance}
& \multicolumn{3}{c}{\textbf{Aware}}
& \multicolumn{3}{c}{\textbf{Blind}} \\
\cmidrule(lr){3-5}
\cmidrule(lr){6-8}
&
&
\textbf{DINOv2}
& \textbf{CLIP}
& \textbf{DeiT}
& \textbf{DINOv2}
& \textbf{CLIP}
& \textbf{DeiT} \\
\midrule

LoRA rank
& 33.3
& $\mathbf{78.3}^{*}$
& $75.9^{*}$
& $75.4^{*}$
& $60.1^{*}$
& $\mathbf{74.6}^{*}$
& $71.6^{*}$ \\

LoRA scaling
& 33.3
& $55.8^{*}$
& $54.5^{*}$
& $\mathbf{58.7}^{*}$
& $58.0^{*}$
& $55.8^{*}$
& $\mathbf{58.8}^{*}$ \\

Learning rate
& 33.3
& $\mathbf{42.0}^{*}$
& $40.6$
& $36.2$
& $\mathbf{34.8}$
& $31.2$
& $30.4$ \\

Batch size
& 33.3
& $\mathbf{36.2}$
& $\mathbf{36.2}$
& $35.5$
& $34.8$
& $\mathbf{35.5}$
& $34.8$ \\

Training steps
& 33.3
& $\mathbf{43.5}^{*}$
& $39.9^{*}$
& $36.4$
& $\mathbf{42.8}^{*}$
& $\mathbf{42.8}^{*}$
& $35.9$ \\

LoRA dropout
& 50.0
& $\mathbf{52.6}$
& $51.3$
& $50.7$
& $\mathbf{52.9}$
& $50.0$
& $49.3$ \\

\bottomrule
\end{tabular}
\vspace{-2mm}
\end{table*}

\vspace{-2mm}
\paragraph{Base-Checkpoint and Data Transfer.}
Table~\ref{tab:checkpoint_data_transfer_full}
reports results from two additional victim
collections, each containing 72 models.
The first replaces the original base
checkpoint with Realistic Vision v5.1
while preserving the model architecture.
The second retains the original base
checkpoint but replaces the fine-tuning
corpus with 833 Naruto images.

The probing protocol and attacker training
collection remain unchanged in both
experiments.

\begin{table*}[t]
\centering
\caption{
Hyperparameter recovery accuracy (\%)
under changes in base-model weights
and fine-tuning data.
Bold indicates the highest accuracy per row
within each evaluation setting.
An asterisk denotes significance after
Benjamini--Hochberg correction across
the six hyperparameters within each
evaluation setting. Accuracies are the highest observed across
four classifier families, selected using
victim labels. Significance markers are not adjusted for classifier selection.
}
\label{tab:checkpoint_data_transfer_full}
\small
\setlength{\tabcolsep}{5pt}
\begin{tabular}{lccccccc}
\toprule
\textbf{Hyperparameter}
& \textbf{Chance}
& \multicolumn{3}{c}{\textbf{Different Base Weights}}
& \multicolumn{3}{c}{\textbf{Different Training Data}} \\
\cmidrule(lr){3-5}
\cmidrule(lr){6-8}
&
&
\textbf{DINOv2}
& \textbf{CLIP}
& \textbf{DeiT}
& \textbf{DINOv2}
& \textbf{CLIP}
& \textbf{DeiT} \\
\midrule

LoRA rank
& 33.3
& $\mathbf{70.8}^{*}$
& $69.4^{*}$
& $69.4^{*}$
& $\mathbf{78.3}^{*}$
& $75.8^{*}$
& $77.2^{*}$ \\

LoRA scaling
& 33.3
& $45.6^{*}$
& $37.2$
& $\mathbf{45.8}$
& $55.3^{*}$
& $\mathbf{58.3}^{*}$
& $51.4$ \\

Learning rate
& 33.3
& $\mathbf{33.3}$
& $30.6$
& $26.4$
& $\mathbf{50.0}^{*}$
& $40.3$
& $40.3$ \\

Batch size
& 33.3
& $41.7$
& $42.2$
& $\mathbf{44.4}^{*}$
& $\mathbf{40.0}$
& $38.3$
& $35.8$ \\

Training steps
& 33.3
& $\mathbf{44.4}^{*}$
& $37.5$
& $40.3$
& $40.0$
& $\mathbf{43.1}$
& $40.3^{*}$ \\

LoRA dropout
& 50.0
& $50.0$
& $51.4$
& $\mathbf{52.2}$
& $48.6$
& $\mathbf{58.3}$
& $50.3$ \\

\bottomrule
\end{tabular}
\end{table*}

\vspace{-2mm}
\paragraph{Discussion.}
LoRA rank is the only hyperparameter
that remains statistically recoverable
across every transfer setting and
visual encoder. LoRA scaling also
retains measurable information under
several shifts, whereas recovery of
learning rate, batch size, and training
steps is less consistent.

The architecture-blind results further
show that the effect of using an
incorrect base-model reference depends
on the visual encoder. Rank recovery
decreases substantially with DINOv2
but remains comparatively stable with
CLIP and DeiT.

These results establish that the
observed transfer is strongest for
LoRA rank. They do not imply that
all components of the training recipe
generalize equally across model
architectures, pretrained weights,
and fine-tuning datasets.

\vspace{-2mm}
\subsection{Fine-Tuning Method Identification}
\label{app:finetuning_method}

We train 27 full-UNet fine-tunes of
Stable Diffusion v1.5 and compare them
with 27 LoRA models using identical
data, prompts, seeds, and optimizer.
The full fine-tunes vary learning rate,
training steps, and batch size.
We use the same 78-dimensional fingerprints
and repeated model-level cross-validation
as in the primary evaluation.

\begin{table}[t]
    \centering
    \caption{
    Fine-tuning method identification accuracy
    (\%) using a fixed random forest.
    Matched results are mean $\pm$ standard
    deviation over 20 recipe-matched samples.
    Chance accuracy is 50\%.
    }
    \label{tab:finetuning_method}
    \small
    \begin{tabular}{lcc}
        \toprule
        \textbf{Encoder}
        & \textbf{Original}
        & \textbf{Matched} \\
        \midrule
        DINOv2 & 86.5 & $87.7\pm3.7$ \\
        CLIP   & 86.3 & $87.8\pm3.2$ \\
        DeiT   & 86.1 & $86.8\pm3.4$ \\
        \bottomrule
    \end{tabular}
\end{table}

Table~\ref{tab:finetuning_method} reports
fine-tuning method identification accuracy
across the three encoders.
The original comparison uses 27 models
per fine-tuning method. Because the
learning-rate grids differ, we construct
a matched control using 18 full fine-tunes,
each paired with a LoRA model having
identical learning rate, training steps,
and batch size. We repeat this matching
20 times. Accuracy remains
86.8--87.8\% under matching,
indicating that the observed signal
is not explained by these recipe
differences.

\vspace{-2mm}
\subsection{Rank Recovery on SDXL}
\label{app:sdxl_transfer}

We evaluate 27 SDXL LoRA victims spanning
three ranks, three learning rates, and
three training budgets, with LoRA scaling,
batch size, and dropout held fixed.
Generation uses SDXL's native
1024-pixel resolution; images are
downsampled to 512 pixels before
feature extraction.

\begin{table}[t]
    \centering
    \caption{
    Exact LoRA-rank recovery (\%) on
    27 SDXL victims. Zero-shot uses only
    SD v1.5 shadows; SDXL-matched uses
    18 SDXL training models per fold.
    Chance accuracy is 33.3\%.
    }
    \label{tab:sdxl_rank}
    \small
    \begin{tabular}{lcc}
        \toprule
        \textbf{Encoder}
        & \textbf{Zero-shot}
        & \textbf{SDXL-matched} \\
        \midrule
        DINOv2 & 37.0 & 92.6 \\
        CLIP   & 40.7 & 92.6 \\
        DeiT   & 40.7 & 92.6 \\
        \bottomrule
    \end{tabular}
\end{table}

Table~\ref{tab:sdxl_rank} reports
exact LoRA-rank recovery on SDXL victims
under zero-shot and architecture-matched
evaluation settings.
The zero-shot evaluation trains a fixed
300-tree random forest on 297 SD v1.5
shadows without adaptation.
Exact-rank recovery reaches
37.0--40.7\% and is not statistically
significant ($p\geq0.235$).

For architecture-matched evaluation,
we use repeated stratified three-fold
model-level cross-validation on the
27 SDXL models.
Accuracy reaches 92.6\% across all
encoders (permutation $p=0.001$).
Leave-one-recipe-out evaluation yields
the same accuracy, with each held-out
learning-rate and training-step combination
excluded from training.

These results provide a small-scale
feasibility demonstration rather than
a replication of the full 297-model
evaluation. They also show that
exact-rank recovery does not transfer
reliably from SD v1.5 to SDXL without
architecture-matched shadows.

\vspace{-2mm}
\subsection{Generalization to Disjoint Training Data}
\label{app:disjoint_data}
\vspace{-2mm}
We evaluate generalization to disjoint
same-domain training images using nine
matched recipes, with LoRA scaling
fixed at $\alpha=16$. The two corpora
are screened for overlap using
perceptual hashes and DINOv2 embeddings.

Table~\ref{tab:disjoint_data} reports
the recovery results, with permutation
testing conducted as described in
Appendix~\ref{app:permutation_details}.

\begin{table}[t]
    \centering
    \caption{
    Recovery under disjoint same-domain
    training data using nine matched recipes
    ($\alpha=16$). Accuracy is reported
    in percent; retention is chance-adjusted.
    Permutation $p$-values refer to
    disjoint-corpus recovery.
    Accuracies are averaged over five seeded
    fits, while $p$-values are computed from
    the first fit using 10,000 label
    permutations against fixed predictions,
    without retraining the classifier.
    }

    \label{tab:disjoint_data}
    \small
    \setlength{\tabcolsep}{5pt}
    \begin{tabular}{llcccc}
        \toprule
        \textbf{Hyperparameter}
        & \textbf{Encoder}
        & \textbf{Same}
        & \textbf{Disjoint}
        & \textbf{Retention}
        & $\boldsymbol{p}$ \\
        \midrule
        \multirow{3}{*}{LoRA rank}
        & DINOv2 & 100.0 & 100.0 & 100\% & 0.0007 \\
        & CLIP   & 100.0 & 91.1  & 87\%  & 0.0023 \\
        & DeiT   & 100.0 & 100.0 & 100\% & 0.0007 \\
        \midrule
        \multirow{3}{*}{Learning rate}
        & DINOv2 & 70.4 & 44.4 & 30\% & 0.341 \\
        & CLIP   & 74.1 & 53.3 & 49\% & 0.341 \\
        & DeiT   & 70.4 & 53.3 & 54\% & 0.341 \\
        \bottomrule
    \end{tabular}
\end{table}

\vspace{-2mm}
\subsection{Detailed Fingerprint Ablation}
\label{app:fingerprint_ablation}
\vspace{-2mm}
We evaluate the contribution of each
behavioral fingerprint block using
DINOv2 representations and the fixed
300-tree random forest. All experiments
follow the primary model-level
evaluation protocol.

\vspace{-2mm}
\paragraph{Individual Feature Blocks.}
Table~\ref{tab:fingerprint_ablation}
reports LoRA rank recovery using each
feature block independently.

\begin{table}[t]
\centering
\caption{
LoRA rank recovery using individual behavioral
feature blocks. The complete 78-dimensional
fingerprint provides the reference accuracy.
All results use DINOv2-based fingerprints.
}
\label{tab:fingerprint_ablation}
\small
\setlength{\tabcolsep}{5pt}
\begin{tabular}{lcc}
\toprule
\textbf{Feature configuration}
& \textbf{Dim.}
& \textbf{Accuracy (\%)} \\
\midrule
Complete fingerprint
& 78 & 85.4 \\
\midrule
Base-model drift
& 8 & 79.1 \\
Output diversity
& 8 & 82.6 \\
Prompt sensitivity
& 14 & 79.6 \\
Texture
& 20 & 82.8 \\
Text--image alignment
& 8 & 81.7 \\
Cross-prompt consistency
& 8 & 78.9 \\
Color
& 12 & \textbf{86.2} \\
\bottomrule
\end{tabular}
\end{table}

\vspace{-2mm}
\paragraph{Leave-One-Out Ablation.}
Removing individual blocks from the
complete fingerprint yields rank
accuracies between 84.0\% and 86.3\%,
compared with 85.4\% using all seven
blocks. These results suggest
substantial predictive redundancy
among the fingerprint components.

\vspace{-2mm}
\paragraph{Encoder-Specific Feature Ablation.}
To determine whether shared fingerprint
dimensions account for cross-encoder
agreement, we remove all 40
encoder-independent dimensions and
retain only the 38 encoder-specific
dimensions. Using the primary model-level
evaluation protocol, LoRA-rank accuracy
remains 82.9\%, 80.5\%, and 83.8\%
for DINOv2, CLIP, and DeiT,
respectively, compared with
85.4\%, 85.0\%, and 85.7\%
using the complete fingerprint.
All five previously recoverable
hyperparameters remain significantly
above chance ($p\leq0.005$).
These results indicate that
cross-encoder agreement is not
solely attributable to shared
fingerprint dimensions.

\vspace{-2mm}
\subsection{Feature-Block Analysis of Transfer}
\label{app:feature_block_transfer}

We investigate which fingerprint components
support LoRA-rank recovery across architecture
and training-data shifts. Using the fixed
300-tree random forest, we evaluate the full
fingerprint, base-drift features alone
($\mathbf{v}^{(1)}$), all features excluding
base drift, and encoder-independent pixel
statistics ($\mathbf{v}^{(4)}$ and
$\mathbf{v}^{(7)}$). We also evaluate the
encoder-specific feature subset
($\mathbf{v}^{(1)}$, $\mathbf{v}^{(2)}$,
$\mathbf{v}^{(3)}$, and $\mathbf{v}^{(6)}$).

\begin{table*}[t]
    \centering
    \caption{
    LoRA-rank recovery accuracy (\%) using
    different fingerprint components under
    architecture transfer. Pixel-only features
    are independent of the visual encoder.
    All results use the fixed 300-tree random
    forest, so the ``Full'' rows differ from
    Table~\ref{tab:transfer_rank}, which reports
    the best of four classifiers.
    }
    \label{tab:feature_block_transfer}
    \small
    \setlength{\tabcolsep}{5pt}
    \begin{tabular}{llccc}
        \toprule
        \textbf{Setting}
        & \textbf{Features}
        & \textbf{DINOv2}
        & \textbf{CLIP}
        & \textbf{DeiT} \\
        \midrule
        \multirow{5}{*}{Aware}
        & Full
        & 77.0 & 75.9 & 75.1 \\
        & Base drift only
        & 62.6 & 71.3 & 66.5 \\
        & Without base drift
        & 72.5 & 75.9 & 77.8 \\
        & Pixel only
        & 69.0 & 69.0 & 69.0 \\
        & Encoder-specific
        & 74.2 & 75.8 & 74.5 \\
        \midrule
        \multirow{5}{*}{Blind}
        & Full
        & 55.7 & 62.0 & 71.6 \\
        & Base drift only
        & 54.3 & 54.9 & 34.1 \\
        & Without base drift
        & 72.5 & 75.9 & 77.8 \\
        & Pixel only
        & 69.0 & 69.0 & 69.0 \\
        & Encoder-specific
        & 55.8 & 56.8 & 57.1 \\
        \bottomrule
    \end{tabular}
\end{table*}

Removing base drift substantially improves
architecture-blind rank recovery, particularly
for DINOv2. Base-drift features alone
perform less consistently when the attacker
uses an incorrect base checkpoint.
In contrast, pixel-only features retain
69.0\% accuracy without requiring knowledge
of the victim's base model.

Table~\ref{tab:feature_block_transfer} results indicate that base-drift
features contribute to checkpoint
sensitivity, while checkpoint-independent
features preserve substantial transferable
rank information. The contribution of each
block is not uniform across settings.

\vspace{-2mm}
\subsection{Detailed Adapter-Drift Controls}
\label{app:drift_control}
\vspace{-2mm}
We evaluate whether behavioral recovery
can be explained by the magnitude of
the learned LoRA adapter. The controls
use the adapter statistics $\|A\|$,
$\|B\|$, and $\|A\|\|B\|$, which are
unavailable to the black-box attacker.

\begin{table}[t]
\centering
\caption{
Controlling for adapter drift. Accuracy is
reported for LoRA rank and scaling using
DINOv2-based fingerprints. Drift-only uses
adapter norms, which are unavailable to
the black-box attacker. Stratified results
correspond to three equal-sized groups
($n=99$ each) formed according to $\|B\|$.
The behavioral-fingerprint row comes from
the drift-control run; its scaling accuracy
(71.9\%) differs slightly from
Table~\ref{tab:recipe_recovery} (72.8\%),
and the other rows are compared against it.
}
\label{tab:drift_control}
\small
\setlength{\tabcolsep}{4pt}
\begin{tabular}{lcc}
\toprule
\textbf{Configuration}
& \textbf{Rank (\%)}
& \textbf{Scaling (\%)} \\
\midrule
Behavioral fingerprint
& 85.4 & 71.9 \\
Adapter norms only
& 99.9 & 46.8 \\
\midrule
Stratified: low drift
& 85.7 & 64.9 \\
Stratified: medium drift
& 78.8 & 72.3 \\
Stratified: high drift
& 88.7 & 86.4 \\
\midrule
Drift-residualized features
& 82.7 & 70.1 \\
\bottomrule
\end{tabular}
\end{table}

\vspace{-2mm}
\paragraph{Drift Stratification.}
Table~\ref{tab:drift_control}
summarizes the adapter-drift controls.
We partition the 297 models into
three equal-sized groups according
to $\|B\|$.

\vspace{-2mm}
\paragraph{Drift Residualization.}
After removing the linear association
with $\log\|B\|$, rank and scaling
accuracies remain at 82.7\% and
70.1\%, respectively. These controls
show that recovery is not fully
explained by this measured linear
association, although other
relationships with adapter-update
magnitude may remain.

\subsection{Rank Recovery Under Matched
Effective-Update Norms}
\label{app:matched_norm}

We examine whether the
behavioral fingerprint of LoRA rank
persists after controlling for the
magnitude of the effective adapter
update.

\paragraph{Effective-Update Norm.}
For each LoRA layer $\ell$, the
effective update is
\begin{equation}
\Delta W_{\ell}
=
\frac{\alpha}{r}B_{\ell}A_{\ell}.
\end{equation}
We aggregate the update magnitude
across LoRA layers as
\begin{equation}
\|\Delta W\|_F
=
\left(
\sum_{\ell}
\left\|
\frac{\alpha}{r}
B_{\ell}A_{\ell}
\right\|_F^2
\right)^{1/2}.
\end{equation}
Unlike $\|B\|$, this quantity is
invariant to reciprocal rescaling
of the LoRA factors.

\paragraph{Matching Protocol.}
We compute effective-update norms
for all 297 SD v1.5 LoRA adapters.
We construct rank-4/16/64 triplets
without replacement, requiring all
pairwise differences in
$\log_{10}\|\Delta W\|_F$ to be at
most 0.15. Among eligible triplets,
we prefer agreement in LoRA scaling,
learning rate, and training steps.
Matching uses no behavioral features
or prediction outcomes.

The resulting cohort contains
64 triplets (192 models).
The maximum cross-rank standardized
mean difference in log update norm
decreases from 0.97 to 0.11.
Matching also changes the distribution
of other recipe components, motivating
additional nuisance-variable controls.

\paragraph{Evaluation Protocol.}
We use DINOv2 fingerprints and a
300-tree random forest with
three-fold, ten-repeat model-level
cross-validation. Feature scaling
is fitted within training folds,
and significance is assessed using
1,000 permutations.

We compare behavioral fingerprints
against three controls: effective-update
norm alone, the remaining recipe
components (scaling, learning rate,
training steps, and batch size), and
their combination. All methods use
identical evaluation splits.

\begin{table}[t]
    \centering
    \caption{
    LoRA-rank recovery on 192 models
    matched by effective-update norm.
    All predictors use the fixed
    300-tree random forest.
    }
    \label{tab:matched_update_norm}
    \small
    \setlength{\tabcolsep}{4pt}
    \begin{tabular}{lccc}
        \toprule
        \textbf{Input}
        & \textbf{Acc. (\%)}
        & \textbf{95\% CI}
        & $\boldsymbol{p}$ \\
        \midrule
        Behavioral fingerprint
        & \textbf{85.2}
        & 79.5--89.5
        & 0.001 \\
        Update norm only
        & 44.4
        & 37.5--51.4
        & 0.003 \\
        Other recipe components
        & 31.7
        & 25.5--38.6
        & 0.620 \\
        Recipe components + norm
        & 52.9
        & 45.9--59.9
        & 0.001 \\
        \midrule
        Chance
        & 33.3
        & --
        & -- \\
        \bottomrule
    \end{tabular}
\end{table}

\paragraph{Results.}
Table~\ref{tab:matched_update_norm}
reports rank recovery on the matched
cohort. Behavioral fingerprints achieve
85.2\% accuracy, compared with 85.4\%
on the original 297 models, although
these estimates are not paired.

Update norm alone achieves 44.4\%,
while the remaining recipe components
achieve 31.7\%. Combining these
components with update norm increases
accuracy to 52.9\%, still 32.3
percentage points below the behavioral
fingerprint (95\% paired bootstrap CI:
25.4--39.3). The bootstrap resamples
the 64 matched triplets. All fingerprint misclassifications
occur between adjacent rank classes.

\paragraph{Scope.}
Matching controls for measured
effective-update magnitude but does
not eliminate all differences in
adapter updates or interactions among
training hyperparameters. Thus,
the results demonstrate rank
recoverability within the matched
cohort, rather than complete
independence from adapter drift.

\vspace{-2mm}
\section{Additional Query-Efficiency and
Inference-Condition Experiments}
\label{app:query_inference}
\vspace{-2mm}
This appendix provides additional results for
the query-efficiency and inference-condition
experiments discussed in
Section~\ref{sec:query_inference}.

\vspace{-2mm}
\subsection{Images-per-Prompt Evaluation}
\label{app:seed_budget}
\vspace{-2mm}
We evaluate the effect of repeated
sampling by fixing the 96 probing
prompts and varying the number of
images per prompt from one to eight.
Reduced fingerprints are constructed
from subsets of cached generations,
keeping the underlying models and
prompts unchanged.

\begin{table}[t]
\centering
\caption{
Hyperparameter recovery accuracy (\%) as the
number of images per prompt varies.
All configurations use the same 96 prompts
and DINOv2-based fingerprints.
}
\label{tab:query_efficiency}
\small
\setlength{\tabcolsep}{4pt}
\begin{tabular}{lcccc}
\toprule
& \multicolumn{4}{c}{\textbf{Images per prompt}} \\
\cmidrule(lr){2-5}
\textbf{Hyperparameter}
& \textbf{1}
& \textbf{2}
& \textbf{4}
& \textbf{8} \\
\midrule
LoRA rank
& 84.0 & 85.0 & 86.1 & 85.4 \\
LoRA scaling
& 66.6 & 70.2 & 70.9 & 72.8 \\
Learning rate
& 54.3 & 54.7 & 55.3 & 55.7 \\
Batch size
& 50.7 & 51.0 & 51.9 & 49.4 \\
Training steps
& 56.5 & 55.9 & 56.0 & 55.9 \\
\bottomrule
\end{tabular}
\end{table}

Table~\ref{tab:query_efficiency}
shows that rank recovery remains
relatively stable as the number of
images per prompt decreases, whereas
LoRA scaling benefits more substantially
from repeated sampling.

\vspace{-2mm}
\subsection{Seed-Independent Recovery}
\label{app:seed_independent}
We evaluate the effect of removing
inference-seed alignment using a
48-dimensional fingerprint comprising
texture, text-image alignment,
cross-prompt consistency, and color
features. The seed-independent setting
uses one image per prompt, sampled
independently for each model and prompt
from eight cached generations.
We compare this setting with aligned-seed
sampling and the eight-image reference.
All results use DINOv2, a fixed 300-tree
random forest, and model-level
cross-validation.

\begin{table}[t]
    \centering
    \caption{
    Hyperparameter recovery accuracy (\%)
    under different seed-alignment settings.
    The seed-independent results are averaged
    over five random draws. All columns use the same 48-dimensional
    fingerprint (texture, text--image alignment,
    cross-prompt consistency, and color), so
    the 8-image column differs from the
    78-dimensional results in
    Table~\ref{tab:recipe_recovery}.
    }
    \label{tab:seed_independent}
    \small
    \setlength{\tabcolsep}{4pt}
    \begin{tabular}{lccc}
        \toprule
        \textbf{Hyperparameter}
        & \textbf{8 images}
        & \textbf{Aligned}
        & \textbf{Independent} \\
        \midrule
        LoRA rank
        & 86.1 & 84.9 & $77.5\pm0.6$ \\
        LoRA scaling
        & 74.6 & 67.3 & 56.5 \\
        Learning rate
        & 53.8 & 50.9 & 48.7 \\
        Training steps
        & 57.3 & 56.6 & 47.4 \\
        Batch size
        & 50.2 & 50.2 & 38.8 \\
        LoRA dropout
        & 54.7 & 53.4 & 51.1 \\
        \bottomrule
    \end{tabular}
\end{table}

Table~\ref{tab:seed_independent} shows
that removing seed alignment reduces
rank accuracy from 84.9\% to 77.5\%,
still well above the 33.3\% chance level.
Scaling recovery also declines, while
batch-size recovery is no longer
statistically significant.

\vspace{-2mm}
\subsection{Prompt-Budget Evaluation}
\label{app:prompt_budget}
\vspace{-2mm}
The primary probing protocol generates eight
images for each of 96 prompts, requiring
768 images per model. To measure the effect
of the number of prompts independently,
we fix one image per prompt and evaluate
prompt budgets of 8, 16, 24, 48, and 96.

Prompt subsets are sampled as complete groups
consisting of one original prompt and its
three perturbations. This preserves the
parent--child relationships required by
the prompt-sensitivity features. We use
20 independently sampled subsets for each
budget below 96 prompts. The complete
96-prompt configuration is deterministic.

The same prompt subset is used for all
models within each replicate. We evaluate
the resulting DINOv2 fingerprints using
the model-level cross-validation protocol
and report the highest accuracy among
the evaluated prediction architectures.

\begin{table}[t]
\centering
\caption{
Recovery accuracy (\%) across prompt budgets.
One image is generated per prompt.
Results for budgets below 96 are reported
as mean $\pm$ standard deviation over
20 prompt-subset replicates.
The evaluation uses pooled model-level
cross-validation and DINOv2 fingerprints.
}
\label{tab:appendix_prompt_budget}
\small
\setlength{\tabcolsep}{5pt}
\begin{tabular}{lccccc}
\toprule
\textbf{Hyperparameter}
& \multicolumn{5}{c}{\textbf{Number of Prompts}} \\
\cmidrule(lr){2-6}
& \textbf{8}
& \textbf{16}
& \textbf{24}
& \textbf{48}
& \textbf{96} \\
\midrule

LoRA rank
& $82.9 \pm 1.1$
& $82.9 \pm 1.9$
& $83.9 \pm 1.5$
& $84.3 \pm 1.1$
& 84.0 \\

LoRA scaling
& $65.6 \pm 3.3$
& $67.3 \pm 2.5$
& $68.0 \pm 1.7$
& $68.0 \pm 1.2$
& 66.6 \\

Learning rate
& $53.6 \pm 1.8$
& $53.4 \pm 2.0$
& $54.2 \pm 2.0$
& $54.1 \pm 1.5$
& 54.3 \\

Batch size
& $49.4 \pm 2.1$
& $50.4 \pm 1.9$
& $51.1 \pm 2.3$
& $50.8 \pm 1.6$
& 50.7 \\

Training steps
& $56.0 \pm 2.2$
& $55.8 \pm 1.9$
& $55.9 \pm 1.6$
& $56.3 \pm 1.2$
& 56.5 \\

LoRA dropout
& $56.2 \pm 2.3$
& $56.6 \pm 2.9$
& $56.5 \pm 2.4$
& $56.7 \pm 1.9$
& 57.9 \\

\bottomrule
\end{tabular}
\vspace{-2mm}
\end{table}

Table~\ref{tab:appendix_prompt_budget}
shows relatively small differences across
the evaluated prompt budgets. Rank accuracy
increases from $82.9\%\pm1.1\%$ using eight
prompts to 84.0\% using all 96 prompts.

Combining this experiment with the
images-per-prompt evaluation in
Table~\ref{tab:query_efficiency} indicates
that a substantially smaller probing budget
can preserve much of the observed recovery
performance. The fixed-classifier evaluation additionally
confirms low-query rank recovery on
independently held-out victims.
These results remain specific to
DINOv2; comparable query requirements
have not been established for
other visual encoders.

At the eight-prompt operating point, only
two complete prompt groups are available.
Consequently, the full set of probing
domains cannot be represented, and some
domain-specific feature entries are absent.
The reported accuracy therefore applies
to this reduced feature configuration.

\vspace{-2mm}
\paragraph{Fixed-Predictor and Held-Out Validation.}

To assess whether eight-prompt recovery
depends on predictor selection or pooled
cross-validation, we repeat the evaluation
using a fixed 300-tree random forest.
We consider pooled $3\times10$ model-level
cross-validation over 297 models and
a held-out evaluation trained on
162 shadow models and tested on
135 independent victims.
For the eight-prompt setting, we report
mean accuracy and standard deviation
over 20 randomly sampled prompt subsets.
The held-out evaluation uses five seeded
classifier fits and 1,000 permutations.

\begin{table}[t]
\centering
\caption{
Hyperparameter recovery accuracy (\%)
under the fixed 300-tree random forest
with 8 prompts (one image each) and
96 prompts (eight images each, 768 images).
Pooled CV uses 297 models, while
held-out evaluation trains on 162
shadow models and tests on 135 victims.
Eight-prompt results are mean $\pm$
standard deviation over 20 random subsets.
}
\label{tab:prompt8_fixed_rf}
\small
\setlength{\tabcolsep}{5pt}
\begin{tabular}{lcccc}
\toprule
\textbf{Hyperparameter}
& \multicolumn{2}{c}{\textbf{Pooled CV}}
& \multicolumn{2}{c}{\textbf{Held-out}} \\
\cmidrule(lr){2-3}
\cmidrule(lr){4-5}
& \textbf{8}
& \textbf{96}
& \textbf{8}
& \textbf{96} \\
\midrule

LoRA rank
& $82.6 \pm 1.1$
& 85.4
& $78.0 \pm 2.7$
& 77.9 \\

LoRA scaling
& $65.6 \pm 3.2$
& 72.8
& $59.6 \pm 4.5$
& 67.9 \\

Learning rate
& $52.8 \pm 1.8$
& 54.4
& $51.0 \pm 2.7$
& 50.5 \\

Batch size
& $49.1 \pm 2.1$
& 49.4
& $44.3 \pm 3.9$
& 43.6 \\

Training steps
& $55.6 \pm 2.2$
& 55.9
& $53.2 \pm 1.9$
& 50.7 \\

LoRA dropout
& $54.6 \pm 1.8$
& 55.0
& $53.0 \pm 2.7$
& 52.3 \\

\bottomrule
\end{tabular}
\vspace{-2mm}
\end{table}

Table~\ref{tab:prompt8_fixed_rf}
shows that eight-prompt rank recovery
remains comparable under the fixed
classifier and predictor selection.
On independently held-out victims,
rank accuracy is $78.0\%\pm2.7\%$
with eight prompts, compared with 77.9\% with the full
768-image protocol.
All 20 eight-prompt subsets yield
significant recovery ($p\leq0.001$).
In contrast, LoRA scaling decreases
by 8.3 percentage points under the
reduced budget.
Batch-size and dropout recovery are
not consistently significant across
the eight-prompt subsets.

\vspace{-2mm}
\subsection{Cross-Encoder Inference-Shift Evaluation}
\label{app:inference_cross_encoder}
\vspace{-2mm}
We additionally examine whether the
inference-shift results depend on the
visual encoder used to construct the
behavioral fingerprint.

The experiment uses 135 independently
held-out victim models. Each victim is
queried under five alternative inference
configurations, changing exactly one
parameter relative to the reference
configuration.

\begin{table}[t]
\centering
\caption{
LoRA rank recovery under inference-condition
changes using DINOv2 fingerprints.
The unshifted reference accuracy is 77.9\%.
Blind retains the original base-model
inference configuration; matched uses
the victim's inference configuration.
}
\label{tab:inference_shift}
\small
\setlength{\tabcolsep}{5pt}
\begin{tabular}{lcc}
\toprule
\textbf{Victim configuration}
& \textbf{Blind (\%)}
& \textbf{Matched (\%)} \\
\midrule
Euler sampler
& 67.4 & 68.9 \\
20 inference steps
& 71.9 & 71.1 \\
50 inference steps
& 73.3 & 74.1 \\
Guidance = 5.0
& 51.0 & 63.0 \\
Guidance = 12.0
& 77.8 & 81.2 \\
\bottomrule
\end{tabular}
\end{table}

We evaluate DINOv2, CLIP, and DeiT
fingerprints separately. In the blind
setting, the attacker retains the
original base-model inference
configuration.

To compare encoders with different
unshifted accuracies, we report the
fraction of above-chance performance
retained under each shift:
\begin{equation}
R =
\frac{a_{\mathrm{shift}}-a_{\mathrm{chance}}}
     {a_{\mathrm{base}}-a_{\mathrm{chance}}},
\label{eq:inference_retention}
\end{equation}
where $a_{\mathrm{shift}}$ is accuracy
under the changed inference configuration,
$a_{\mathrm{base}}$ is the corresponding
unshifted accuracy, and
$a_{\mathrm{chance}}$ is uniform-chance
accuracy.

The unshifted rank accuracies are
77.9\%, 81.5\%, and 80.0\% for
DINOv2, CLIP, and DeiT, respectively.

\begin{table}[t]
\centering
\caption{
Fraction of above-chance LoRA rank
performance retained under inference
shifts. Results use the blind setting
and 135 held-out victim models.
}
\label{tab:appendix_inference_encoders}
\small
\setlength{\tabcolsep}{4pt}
\begin{tabular}{lccc}
\toprule
\textbf{Configuration}
& \textbf{DINOv2}
& \textbf{CLIP}
& \textbf{DeiT} \\
\midrule
Euler sampler
& 0.76 & 0.66 & 0.63 \\
20 inference steps
& 0.86 & 0.68 & 0.73 \\
50 inference steps
& 0.90 & 0.75 & 0.79 \\
Guidance = 5.0
& 0.40 & 0.43 & 0.49 \\
Guidance = 12.0
& 1.00 & 0.92 & 0.94 \\
\bottomrule
\end{tabular}
\end{table}

Table~\ref{tab:appendix_inference_encoders}
shows that the principal inference-shift
finding is consistent across all three
encoders. Changing the sampler or
inference-step count preserves between
63\% and 90\% of the original
above-chance rank performance.

Reducing classifier-free guidance to
5.0 produces the largest degradation
for every encoder, retaining only
40--49\% of the original signal.
Increasing guidance to 12.0 instead
retains 92--100\%.

Thus, the asymmetric effect of
classifier-free guidance is not
specific to DINOv2.

\vspace{-2mm}
\subsection{Matched and Blind Reference Settings}
\label{app:inference_reference}
\vspace{-2mm}
We further compare the blind setting
with a matched-reference setting in
which the base-model generations use
the victim's inference configuration.

\begin{table}[t]
\centering
\caption{
Fraction of above-chance rank performance
retained when the base-model reference
matches the victim's inference settings.
}
\label{tab:appendix_inference_matched}
\small
\setlength{\tabcolsep}{4pt}
\begin{tabular}{lccc}
\toprule
\textbf{Configuration}
& \textbf{DINOv2}
& \textbf{CLIP}
& \textbf{DeiT} \\
\midrule
Euler sampler
& 0.80 & 0.66 & 0.62 \\
20 inference steps
& 0.85 & 0.71 & 0.75 \\
50 inference steps
& 0.91 & 0.77 & 0.81 \\
Guidance = 5.0
& 0.66 & 0.43 & 0.51 \\
Guidance = 12.0
& 1.07 & 1.03 & 1.01 \\
\bottomrule
\end{tabular}
\end{table}

Matching the base-model reference does
not consistently eliminate the effects
of inference shifts. In particular,
under guidance 5.0, DINOv2 retention
increases from 0.40 to 0.66, whereas
CLIP remains at 0.43 and DeiT changes
only from 0.49 to 0.51.

The larger blind-to-matched improvement
observed with DINOv2 therefore does
not generalize across encoders.
The reduction in rank recovery under
lowered guidance cannot be attributed
solely to an incorrectly specified
base-model reference.

\vspace{-2mm}
\subsection{Rank Prediction Errors Under Reduced Guidance}
\label{app:guidance_errors}

We examine rank prediction errors under
classifier-free guidance values of 5.0 and 12.0
using DINOv2 fingerprints in the blind setting.
Table~\ref{tab:appendix_guidance_confusion}
aggregates predictions from five seeded fits
over the same 135 held-out victims.
Each configuration uses its best-performing
classifier, consistent with
Table~\ref{tab:inference_shift}.

\begin{table}[t]
\centering
\caption{
LoRA rank confusion matrices under two
guidance settings. Rows indicate true ranks;
columns indicate predicted ranks.
Counts aggregate five fits over 135 victims.
The selected classifiers are random forest
(guidance 5.0) and XGBoost (guidance 12.0).
}
\label{tab:appendix_guidance_confusion}
\small
\setlength{\tabcolsep}{5pt}
\begin{tabular}{lccc}
\toprule
& \multicolumn{3}{c}{\textbf{Predicted rank}} \\
\cmidrule(lr){2-4}
\textbf{True rank}
& 4 & 16 & 64 \\
\midrule
\multicolumn{4}{c}{Guidance = 5.0 (RF)} \\
\midrule
4  & 0 & 215 & 25 \\
16 & 0 & 139 & 71 \\
64 & 0 & 20  & 205 \\
\midrule
\multicolumn{4}{c}{Guidance = 12.0 (XGBoost)} \\
\midrule
4  & 235 & 5   & 0 \\
16 & 65  & 105 & 40 \\
64 & 30  & 10  & 185 \\
\bottomrule
\end{tabular}
\end{table}

At guidance 5.0, the selected random forest
never predicts rank 4 across any of the
five fits. All 240 predictions for victims
with true rank 4 are assigned to higher-rank
classes, while 205 of the 225 predictions
for true rank 64 are correct.
Exact rank accuracy is 51.0\%, whereas
accuracy within one rank-grid step remains
96.3\%, compared with a uniform-chance
adjacent accuracy of 77.8\%.

At guidance 12.0, the selected XGBoost
classifier achieves 77.8\% exact accuracy
and 95.6\% adjacent accuracy.
Unlike the reduced-guidance setting,
it produces predictions for all three
rank classes.

These results indicate that predictions
remain largely within one rank-grid step,
despite substantial errors in exact recovery.
Because the two configurations use
different selected classifiers, their
confusion matrices do not isolate the
effect of guidance alone.

\vspace{-2mm}
\paragraph{Feature-Block Sensitivity.}
\label{app:guidance_feature_blocks}

To investigate the absence of rank-4
predictions at guidance 5.0, we evaluate
each fingerprint block independently
using a fixed random forest, comparing
rank-4 recall at guidance 7.5 and 5.0.

\begin{table}[t]
    \centering
    \caption{
    Rank-4 recall (\%) from individual
    fingerprint blocks under different
    guidance settings.
    }
    \label{tab:guidance_block_recall}
    \small
    \setlength{\tabcolsep}{5pt}
    \begin{tabular}{lcc}
        \toprule
        \textbf{Feature block}
        & \textbf{CFG 7.5}
        & \textbf{CFG 5.0} \\
        \midrule
        Base drift ($v_1$) & 82 & 17 \\
        Diversity ($v_2$) & 12 & 0 \\
        Perturbation ($v_3$) & 2 & 3 \\
        Texture ($v_4$) & 0 & 0 \\
        Text--image alignment ($v_5$) & 24 & 0 \\
        Cross-prompt consistency ($v_6$) & 98 & 97 \\
        Colour ($v_7$) & 100 & 93 \\
        \bottomrule
    \end{tabular}
\end{table}

Table~\ref{tab:guidance_block_recall}
shows that reducing guidance lowers
rank-4 recall from 82\% to 17\% for
base drift and from 24\% to 0\% for
text--image alignment. In contrast,
cross-prompt consistency and colour
retain 97\% and 93\% recall, respectively.
These results suggest that the prediction
shift is associated with guidance-sensitive
features, particularly base drift, but
do not establish which features cause
the full classifier to stop predicting
rank 4.

\vspace{-2mm}
\section{Additional Evaluation of Deployment-Level Defenses}
\label{app:deployment_defenses}
\vspace{-2mm}
We provide additional experimental details and
results for the output-perturbation evaluation
discussed in Section~\ref{sec:deployment_defenses}.

\vspace{-2mm}
\subsection{Experimental Protocol}
\label{app:defense_protocol}
\vspace{-2mm}
We evaluate four output transformations:
Gaussian noise, JPEG compression, color
quantization, and spatial downscaling.
These transformations modify the generated
images returned to the attacker without
changing the fine-tuned model.

We use 162 shadow models for training and
135 independently held-out AdamW victim models
for evaluation. In the non-adaptive setting, shadow-model
generations and base-model reference images
remain unmodified, and perturbations are
applied only to the victim's generated images
(Appendix~\ref{app:defense_adaptive} evaluates
an attacker that also perturbs its shadow
outputs).

We consider the following perturbation
configurations:

\begin{itemize}
    \item \textbf{Gaussian noise:}
    Standard deviations of
    $\{0,2,4,8,16,32\}/255$.

    \item \textbf{JPEG compression:}
    Compression settings corresponding
    to JPEG qualities down to 10.

    \item \textbf{Color quantization:}
    Removal of up to six bits per
    color channel.

    \item \textbf{Spatial downscaling:}
    Reduction of image resolution
    followed by upsampling to the
    original resolution.
\end{itemize}

We measure image degradation using
peak signal-to-noise ratio (PSNR)
and evaluate recovery using DINOv2-based
behavioral fingerprints.

The unmodified victim images reproduce
the original held-out transfer results:
77.9\% for LoRA rank, 67.9\% for LoRA
scaling, and 56.3\% for learning rate
(best observed; the fixed random forest
gives 77.9\%, 67.9\%, and 50.5\%).

\vspace{-2mm}
\subsection{Recovery Under Output Perturbations}
\label{app:defense_results}
\vspace{-2mm}
Table~\ref{tab:appendix_defense_results}
reports recovery accuracy under the
evaluated perturbation configurations.
The table includes the unmodified baseline
and the measured settings reported
in our perturbation sweep.

\begin{table*}[t]
\centering
\caption{
Hyperparameter recovery accuracy (\%) under
output perturbations. PSNR measures image
degradation relative to the original
generated images. All results use DINOv2
fingerprints and 135 held-out victim models.
An asterisk indicates significance after
Benjamini--Hochberg correction;
``ns'' denotes a non-significant result. 
Reported accuracies are the highest
observed across four classifier
families, selected using held-out
victim labels. They represent
best-observed performance rather
than a selection-free attacker.
Significance markers are not adjusted for classifier selection.
}
\label{tab:appendix_defense_results}
\small
\setlength{\tabcolsep}{6pt}
\begin{tabular}{lccccc}
\toprule
\textbf{Perturbation}
& \textbf{PSNR}
& \textbf{Rank}
& \textbf{Scaling}
& \textbf{LR}
& \textbf{Steps} \\
\midrule
None
& $\infty$
& 77.9*
& 67.9*
& 56.3*
& 53.9* \\
\midrule
Gaussian $\sigma=2$
& 41.8 & 80.0* & 67.7* & 56.3* & 57.8* \\
Gaussian $\sigma=4$
& 36.1
& 77.2*
& 63.7*
& 52.1*
& 52.6* \\
Gaussian $\sigma=8$
& 30.2
& 78.2*
& 61.6*
& 51.1*
& 50.4* \\
Gaussian $\sigma=16$
& 24.3
& 78.1*
& 61.9*
& 49.6*
& 48.1* \\
Gaussian $\sigma=32$
& 18.5
& 75.1*
& 51.4*
& 51.1*
& 45.9* \\
\midrule
JPEG quality 90
& 37.9 & 79.3* & 69.5* & 53.8* & 56.3* \\
JPEG quality 75
& 34.6 & 76.3* & 65.8* & 52.1* & 53.6* \\
JPEG quality 50
& 32.3
& 76.3*
& 61.5*
& 50.5*
& 53.3* \\
JPEG quality 30
& 30.5
& 73.3*
& 63.7*
& 46.7*
& 49.6* \\
JPEG quality 10
& 26.6
& 54.8*
& 55.4*
& 43.7 ns
& 50.4* \\
\midrule
Quantization $-2$ bits
& 46.3 & 77.0* & 64.9* & 47.6* & 52.3* \\
Quantization $-3$ bits
& 40.6 & 73.6* & 63.0* & 49.8* & 54.1* \\
Quantization $-4$ bits
& 34.7
& 63.7*
& 63.7*
& 49.0*
& 51.1* \\
Quantization $-5$ bits
& 28.7
& 61.5*
& 67.4*
& 48.0*
& 49.6* \\
Quantization $-6$ bits
& 22.7
& 51.6*
& 57.8*
& 42.8*
& 46.1* \\
\midrule
Downscale $\times0.75$
& 30.8
& 74.1*
& 57.8*
& 48.9*
& 52.6* \\
Downscale $\times0.50$
& 27.5
& 70.4*
& 58.5*
& 48.9*
& 53.3* \\
Downscale $\times0.25$
& 24.4
& 49.2*
& 55.6*
& 43.1*
& 51.1* \\
Downscale $\times0.125$
& 22.3
& 46.2*
& 49.0*
& 44.0*
& 49.6* \\
\bottomrule
\end{tabular}
\end{table*}

The 19 perturbation settings reveal
substantial differences in leakage
suppression. Mild transformations
provide little protection: Gaussian
noise with $\sigma=2$ yields 80.0\%
rank accuracy, compared with 77.9\%
for unmodified images. Even at
$\sigma=32$, rank accuracy remains
75.1\%.

Spatial downscaling produces the
largest observed reduction in rank
accuracy, reaching 46.2\% when
images are reduced to one-eighth
of their original width and height.
Strong color quantization and JPEG
compression reduce rank accuracy
to 51.6\% and 54.8\%, respectively
(best observed; 48.9\% for JPEG with
the fixed random forest).

Best-observed rank accuracy remains above
the uniform-chance baseline across all 19
perturbation settings. Significance markers
in Table~\ref{tab:appendix_defense_results}
refer to the selected classifier and are
not adjusted for classifier selection.

These results characterize
non-adaptive output perturbations;
the attacker is not retrained
using similarly perturbed
shadow-model generations.

\vspace{-2mm}
\subsection{Image Quality and Leakage Retention}
\label{app:defense_quality}
\vspace{-2mm}
We compare the strongest setting of
each transformation using the
fraction of above-chance rank
performance retained:
\begin{equation}
R =
\frac{a_{\mathrm{perturbed}}-a_{\mathrm{chance}}}
     {a_{\mathrm{original}}-a_{\mathrm{chance}}},
\label{eq:defense_retention}
\end{equation}
where $a_{\mathrm{original}}=0.779$
and $a_{\mathrm{chance}}=1/3$.

\begin{table}[t]
\centering
\caption{
Image quality and rank-leakage retention
at the strongest evaluated setting of
each output transformation.
These operating points have different
PSNR values and should not be interpreted
as an exactly quality-matched comparison.
Rank accuracies are best observed across
four classifiers; with the fixed random
forest, JPEG quality 10 gives 48.9\%.
}
\label{tab:appendix_defense_tradeoff}
\small
\setlength{\tabcolsep}{4pt}
\begin{tabular}{lccc}
\toprule
\textbf{Method}
& \textbf{PSNR}
& \textbf{Rank (\%)}
& \textbf{Retention} \\
\midrule
Gaussian
& 18.5 & 75.1 & 0.94 \\
JPEG
& 26.6 & 54.8 & 0.48 \\
Quantization
& 22.7 & 51.6 & 0.41 \\
Downscaling
& 22.3 & 46.2 & 0.29 \\
\bottomrule
\end{tabular}
\end{table}

Table~\ref{tab:appendix_defense_tradeoff}
shows that the strongest Gaussian
perturbation retains 94\% of the
original above-chance rank
performance, despite reducing
PSNR to 18.5 dB.

By comparison, downscaling retains
29\% at 22.3 dB. The two settings
therefore differ substantially in
both image quality and leakage
suppression.

The complete perturbation curves
also indicate that downscaling
generally produces greater rank
suppression than quantization,
JPEG compression, or Gaussian noise
at comparable image-quality levels.

However, even the strongest
downscaling configuration leaves
rank accuracy above the
33.3\% uniform-chance baseline.

\vspace{-2mm}
\subsection{Adaptive Attacker Against
Output Perturbations}
\label{app:defense_adaptive}

We evaluate a defense-aware attacker
that applies the same output
perturbations to its 162 shadow models,
re-extracts DINOv2 fingerprints, and
retrains the pre-specified 300-tree
random forest. Evaluation uses the
same 135 held-out victims as the
non-adaptive experiment. Base-model
reference images remain unmodified.
We consider the strongest evaluated
setting of each transformation.
No additional diffusion models
are trained.

\begin{table}[t]
\centering
\caption{
LoRA-rank recovery accuracy (\%) under
the strongest output perturbations.
Non-adaptive attacks use clean shadow
outputs, whereas adaptive attacks
retrain on similarly perturbed shadow
outputs. Both use the pre-specified
300-tree random forest, without
classifier selection on victim labels.
The undefended baseline is 77.9\%;
uniform chance is 33.3\%.
}
\label{tab:defense_adaptive}
\small
\setlength{\tabcolsep}{4pt}
\begin{tabular}{lccc}
\toprule
\textbf{Perturbation}
& \textbf{PSNR}
& \textbf{Non-adapt.}
& \textbf{Adaptive} \\
\midrule
Downscale $\times0.125$
& 22.3 & 46.2 & \textbf{79.6} \\
Quantization $-6$ bits
& 22.7 & 51.6 & \textbf{79.6} \\
JPEG quality 10
& 26.6 & 48.9 & \textbf{79.4} \\
Gaussian $\sigma=32$
& 18.5 & 75.1 & \textbf{80.7} \\
\bottomrule
\end{tabular}
\end{table}

\paragraph{Results.}

Table~\ref{tab:defense_adaptive}
shows that adaptation restores
LoRA-rank recovery to 79.4--80.7\%
across all four transformations,
compared with 77.9\% without
perturbation. The largest increase
occurs under downscaling, where
accuracy rises from 46.2\% to 79.6\%.

These results indicate that the
non-adaptive reductions largely
reflect distribution mismatch
between clean shadow outputs and
perturbed victim outputs.
None of the four evaluated
transformations reduces rank
recovery below the undefended
baseline against the defense-aware
random forest.
Adaptation requires reprocessing
existing shadow outputs, without
additional diffusion-model
fine-tuning.

\vspace{-2mm}
\subsection{Scope and Limitations}
\label{app:defense_limitations}

Our evaluation covers
non-adaptive attacks across 19
perturbation settings and adaptive
attacks at the strongest setting
of each transformation. The adaptive
attacker knows the perturbation
mechanism and its strength.
We do not evaluate attackers trained
on mixtures of perturbations or
defenses that randomize their
transformations across queries.

PSNR measures pixel-level distortion
and does not fully capture perceptual
quality or downstream image utility.

Finally, we do not evaluate
training-time privacy mechanisms
such as differentially private
fine-tuning. Whether such methods
can suppress the observed
fingerprints while preserving
generation quality remains
outside the scope of this study.

\end{document}